\documentclass[letterpaper]{article} %
\usepackage{aaai2027}  %
\usepackage[hyphens]{url}  %
\usepackage{graphicx} %
\usepackage{natbib}  %
\usepackage{caption} %
\usepackage{algorithm}
\usepackage{algorithmic}

\usepackage{newfloat}
\usepackage{listings}
\DeclareCaptionStyle{ruled}{labelfont=normalfont,labelsep=colon,strut=off} %
\floatstyle{ruled}
\newfloat{listing}{tb}{lst}{}
\floatname{listing}{Listing}

\usepackage{booktabs}
\usepackage{amsmath}
\usepackage{amssymb}
\usepackage{cleveref}
\usepackage{multirow}
\usepackage{xcolor}
\usepackage{colortbl} %
\newcommand{\rev}[1]{#1}
\newcommand{\revcolor}{}

\title{PointDPS: Diffusion Posterior Sampling for Point Cloud Inverse Problems}
\author{
    Changgyoon Oh\equalcontrib,
    Seonkyu Song\equalcontrib,
    Yuhwan Jeong\equalcontrib,
    Minseok Kim,
    Kuk-Jin Yoon\corresponding
}
\affiliations{
    \rev{KAIST, Visual Intelligence Lab}\\
    \rev{\{changgyoon, seonkyu.song, jeongyh98, alstjrx1x1, kjyoon\}@kaist.ac.kr}
}

\newcommand{\eg}{\emph{e.g.}}

\begin{document}

\maketitle

\begin{abstract}

Diffusion posterior sampling solves inverse problems by guiding a pre-trained diffusion prior with a measurement likelihood. For point clouds, however, this formulation breaks down. Permutation invariance and cardinality-changing measurements render the standard element-wise residual ill-defined. We propose \textbf{PointDPS}, an operator-flexible diffusion posterior sampling framework for zero-shot point cloud inverse problems under explicit forward measurement operators. First, a \textit{forward-backward decoupled routing strategy} fixes the discrete selection as a routing state during differentiation, propagating routing-conditioned measurement gradients through the coordinates retained by a cardinality-changing operator. Second, we define a permutation-invariant measurement likelihood based on the \textit{Energy Distance}, whose global attraction toward the measurement set and self-repulsion among predicted points encourage well-distributed reconstructions. Experiments on ShapeNet and real-scanned USSPA show strong gains over zero-shot inverse-problem baselines across multiple measurement operators.
\end{abstract}

\begin{links}\revcolor
    \link{Project page}{https://pointdps.github.io/}
\end{links}

\section{Introduction}

Inverse problems~\cite{lailly1983sequence, uhlmann2014inverse, jin2017deep, lucas2018using, ongie2020deep} seek to recover an underlying clean signal from observations acquired through a forward measurement process. %
Because the inverse problem is ill-posed, prior knowledge is needed to constrain the solution space. Classical approaches encode this prior using hand-crafted regularizers such as total variation~\cite{rudin1992nonlinear} or sparsity~\cite{donoho2006compressed}. Recent methods instead leverage pre-trained generative models as data-driven priors. In particular, diffusion models have emerged as powerful priors for inverse problems~\cite{chung2023diffusion, kawar2022denoising}. Unlike supervised models trained for a specific degradation, this approach keeps the pre-trained prior fixed and supplies the forward operator only at inference time. A single prior can therefore address different inverse problems in a \textit{zero-shot} manner by changing only the operator, without task-specific training. This flexibility has made diffusion priors a standard tool for 2D image inverse problems such as inpainting, super-resolution, and deblurring.

While these advances have largely centered on 2D images, the same difficulties arise with 3D point cloud. Captured by real sensors, they are often incomplete or corrupted by occlusion, limited coverage, downsampling, and noise, and recovering the underlying geometry is an equally ill-posed problem. At the same time, diffusion models have recently emerged as strong generative priors for 3D shapes~\cite{zeng2022lion, mo2023dit}. In principle, these priors could enable zero-shot 3D inverse problem solving in the same way that image diffusion priors do in 2D. In practice, however, existing zero-shot attempts remain specific to a single degradation, and solving point cloud recovery as a general inverse problem, under an explicit forward operator, is still largely unexplored.

Directly applying image-domain inverse solvers to point clouds is non-trivial. In the image domain, DPS~\cite{chung2023diffusion} recovers the signal by comparing the current prediction with the observation and correcting the prediction to reduce their difference, repeated over the diffusion process. On point clouds, neither the comparison nor the correction remains well defined. The comparison presupposes a correspondence between the prediction and the observation, which pixel positions establish directly in an image but which unordered point sets do not provide, leaving the difference undefined. The correction fails for a different reason. Occlusion or limited sensing keeps only a subset of points through a discrete selection. This selection is not differentiable, so the correction cannot be propagated back to the point coordinates, and it reduces the number of points, so the prediction and the observation differ in size. Overcoming these obstacles requires a differentiable path through such operators together with a measurement formulation that is permutation-invariant and well defined under changing cardinality.

To address these obstacles, we propose \textbf{PointDPS}, a diffusion posterior sampling framework for point cloud inverse problems. PointDPS introduces two components, each targeting one of the failures above. To restore the correction path, a forward-backward decoupled routing strategy fixes the discrete selection during the forward pass and holds it constant during backpropagation. This bypasses the non-differentiable selection while still propagating routing-conditioned measurement gradients to the retained coordinates, leaving the discarded ones unchanged. To replace the ill-defined comparison, we define a permutation-invariant measurement likelihood based on the Energy Distance, which compares two point sets as distributions rather than through fixed pairs. Unlike correspondence-based or entropic set discrepancies, the Energy Distance requires no matching or auxiliary parameters, and its global attraction toward the observation together with a repulsion among predicted points yields smoother guidance and uniform coverage. Across ShapeNet~\cite{chang2015shapenet} and USSPA~\cite{ma2023usspa}, PointDPS solves a range of measurement operators and transfers across datasets, adapting to each degradation by changing only the operator, without task-specific retraining. We summarize our contributions as follows:
\begin{itemize}
    \item  We present PointDPS, a diffusion posterior sampling framework for point cloud inverse problems under explicit forward measurement operators.
    \item  We enable posterior guidance under arbitrary measurement operators through forward-backward decoupled routing for cardinality-changing selection and a correspondence-free Energy Distance likelihood.
    \item  We demonstrate on ShapeNet and real-scanned USSPA that PointDPS handles diverse operators and transfers across datasets without task-specific retraining.
\end{itemize}

\section{Related Works}

\noindent
\textbf{Inverse Problems.}
Classical approaches employ hand-crafted regularizers~\cite{rudin1992nonlinear, donoho2006compressed}, whereas recent methods use generative models as data-driven priors~\cite{bora2017compressed, rezende2015variational,asim2020invertible}.
Diffusion models have emerged as powerful priors for inverse problem solving by incorporating measurement information into reverse sampling~\cite{jalal2021robust,
kawar2022denoising,song2023pseudoinverse,daras2024survey}.
Among them, Diffusion Posterior Sampling (DPS)~\cite{chung2023diffusion} guides reverse sampling using a measurement discrepancy evaluated on the denoised estimate.
However, its standard formulation relies on element-wise residuals between coordinate-aligned signals, which are not directly applicable to unordered point sets that lack fixed point-wise correspondence and may differ in cardinality. PointDPS retains the posterior-guidance principle of DPS while reformulating the forward-operator path and measurement discrepancy for point cloud inverse problems.

\noindent
\textbf{Point Cloud Completion and Zero-Shot Reconstruction.}
Supervised point cloud completion methods learn to reconstruct complete shapes from paired partial-complete point cloud~\cite{yuan2018pcn,yu2021pointr,zhu2023svdformer,mao2024denoising}. Although effective under their training settings, their performance can depend on the partial-observation distribution and typically requires task-specific training. Zero-shot approaches, on the other hand, leverage pre-trained generative priors without paired completion training. NSDS~\cite{cheng2023null} combines a pre-trained point cloud diffusion model with range-null space decomposition by estimating a subsampling matrix through nearest-neighbor correspondences. ComPC~\cite{huang2025compc} optimizes a Gaussian Splatting representation using a pre-trained 2D diffusion prior, while GenPC~\cite{li2025genpc} connects partial point clouds to image-to-3D generators through depth prompting and geometry-preserving fusion. These methods, however, are specialized for the completion task, each built on a different prior and observation model. In contrast, PointDPS provides unified, correspondence-free guidance for diverse prescribed measurement operators, including noisy and composite measurements, of which completion is one instance, without operator-specific retraining.

\noindent
\textbf{Point Cloud Generative Models.} Processing 3D point clouds requires permutation-invariant architectures, a foundation established by PointNet~\cite{qi2017pointnet}. 
Building on this, recent 3D diffusion models~\cite{luo2021diffusion}, including PVD~\cite{zhou20213d}, LION~\cite{zeng2022lion}, and DiT-3D~\cite{mo2023dit}, have achieved state-of-the-art performance in high-fidelity shape generation.
Among these models, PointDPS adopts a pre-trained DiT-3D model as its point cloud generative prior.

\begin{figure*}[t]
    \centering
    \includegraphics[width=0.99\textwidth]{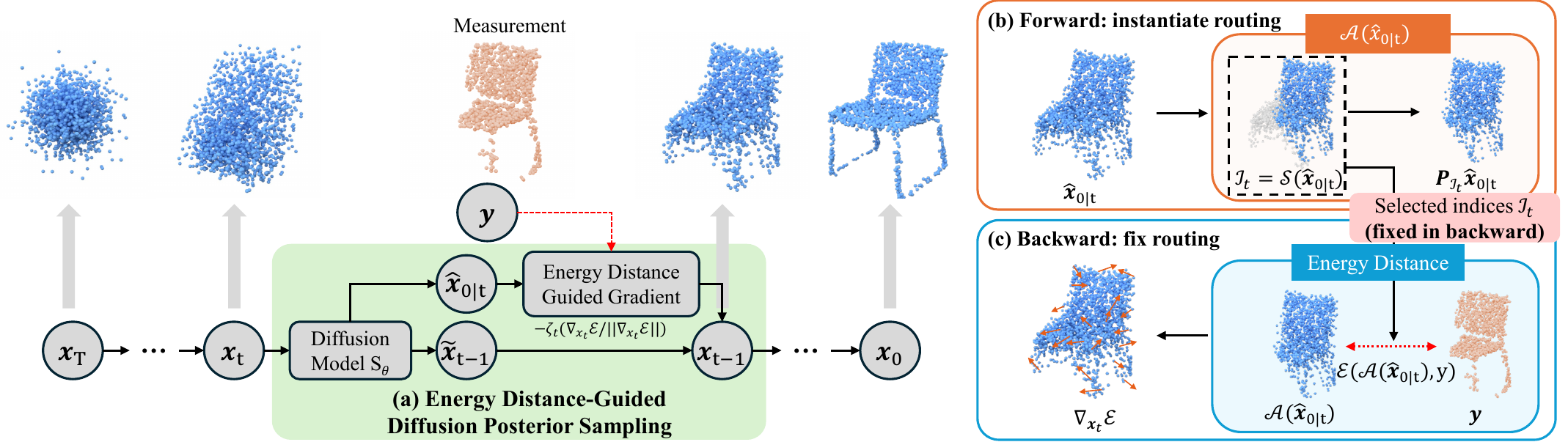}
    \caption{
    Overview of PointDPS.
    (a) At each reverse diffusion step, Energy Distance between the forward-projected denoised estimate and the observation provides the measurement-guidance signal.
    (b) In the forward pass, a selection-based measurement operator is instantiated using discrete routing indices and a coordinate projection.
    (c) During backpropagation, the routing indices are held fixed, and the measurement gradient is propagated through the instantiated projection.
    }
    \label{fig:main}
\end{figure*}

\section{Preliminaries}
\textbf{Score-based Diffusion Models.} Diffusion models~\cite{ho2020denoising, song2021score} transform a data sample $\mathbf{x}_0$ into Gaussian noise $\mathbf{x}_T \sim \mathcal{N}(\mathbf{0}, \mathbf{I})$ through a predefined forward process. Reverse sampling requires the marginal score $\nabla_{\mathbf{x}_t}\log q_t(\mathbf{x}_t)$, which is approximated by a neural network $\mathbf{s}_\theta(\mathbf{x}_t,t)$ using denoising score matching:
\begin{equation}
\min_{\theta}
\mathbb{E}_{t,\mathbf{x}_0,\mathbf{x}_t}
\left[
\left\|
\mathbf{s}_\theta(\mathbf{x}_t,t)
-
\nabla_{\mathbf{x}_t}
\log q_t(\mathbf{x}_t\mid\mathbf{x}_0)
\right\|_2^2
\right].
\end{equation}
Once trained, $\mathbf{s}_\theta$ provides the score estimate used for reverse sampling.

\noindent
\textbf{Diffusion Posterior Sampling for Noisy Inverse Problems.} Inverse problems aim to recover a clean signal $\mathbf{x}_0$ from a degraded observation
\begin{equation}
\label{eq:forward_model}
    \mathbf{y} = \mathcal{A}(\mathbf{x}_0) + \mathbf{n},
\end{equation}
where $\mathcal{A}$ denotes the measurement operator and $\mathbf{n}$ denotes measurement noise. 
Since $\mathcal{A}$ is generally non-injective, plausible clean signals can be sampled from the posterior distribution $p(\mathbf{x}_0\mid\mathbf{y})$.
Within the score-based framework, the time-dependent posterior score decomposes via Bayes' rule:
\begin{equation}
\label{eq:posterior_score}
    \nabla_{\mathbf{x}_t} \log p_t(\mathbf{x}_t | \mathbf{y}) = \nabla_{\mathbf{x}_t} \log p_t(\mathbf{x}_t) + \nabla_{\mathbf{x}_t} \log p_t(\mathbf{y} | \mathbf{x}_t).
\end{equation}

While the pre-trained prior score is approximated as $\nabla_{\mathbf{x}_t} \log p_t(\mathbf{x}_t) \approx \mathbf{s}_\theta(\mathbf{x}_t, t)$, computing the likelihood score $\nabla_{\mathbf{x}_t} \log p_t(\mathbf{y} | \mathbf{x}_t)$ is intractable, as it requires marginalization.
To overcome this, Diffusion Posterior Sampling (DPS)~\cite{chung2023diffusion} approximates $p(\mathbf{y}|\mathbf{x}_t)$ by $p(\mathbf{y}|\hat{\mathbf{x}}_0)$, where $\hat{\mathbf{x}}_0$ is an estimate of $\mathbb{E}[\mathbf{x}_0|\mathbf{x}_t]$ obtained using Tweedie's formula~\cite{efron2011tweedie,kim2021noise2score}.
Under isotropic Gaussian measurement noise, DPS uses the following likelihood guidance:
\begin{equation}
    \label{eq:likelihood_score}
    \nabla_{\mathbf{x}_t}\log p(\mathbf{y} | \mathbf{x}_t) \simeq -\zeta_t \nabla_{\mathbf{x}_t} \|\mathbf{y} - \mathcal{A}(\hat{\mathbf{x}}_0)\|^2_2.
\end{equation}
Here, $\zeta_t$ is a timestep-dependent guidance scale.
This guidance steers reverse sampling toward solutions consistent with the observation.

\section{Method}
\subsection{Problem Formulation}
In point cloud inverse problems, the goal is to recover an underlying clean point cloud from sparse or corrupted measurements generated by a forward measurement operator.

Let $\mathbf{x}_0$ denote the clean point cloud in Eq.~\ref{eq:forward_model}, consisting of $N$ unordered points. We represent it as a coordinate matrix:
\begin{equation}
    \mathbf{x}_0 = [\mathbf{p}_1, \mathbf{p}_2, \dots, \mathbf{p}_N]^{\top} \in \mathbb{R}^{N \times 3},
\end{equation}
where $\mathbf{p}_i=[x_i,y_i,z_i]^\top\in\mathbb{R}^3$, and the $i$-th row is $\mathbf{p}_i^\top$.
Although represented as a coordinate matrix, a point cloud is an unordered set.
Therefore, changing the point order in the coordinate matrix does not change the point set.

Building upon the general inverse problem formulation in~\cref{eq:forward_model}, we instantiate the measurement process for point clouds. The forward operator $\mathcal{A}(\cdot)$ maps the clean point cloud $\mathbf{x}_0$ to a measurement point cloud $\mathbf{y} \in \mathbb{R}^{M \times 3},$ where the output cardinality $M$ may differ from $N$ depending on the measurement operator.
As established in ~\cref{eq:posterior_score}, solving this ill-posed inverse problem requires combining the diffusion prior score $\nabla_{\mathbf{x}_t} \log p_t(\mathbf{x}_t)$ with the measurement likelihood score $\nabla_{\mathbf{x}_t} \log p(\mathbf{y}|\mathbf{x}_t)$.

However, directly applying the likelihood-score formulation in~\cref{eq:likelihood_score} to point cloud introduces two mathematical bottlenecks.
First, realistic forward operators $\mathcal{A}(\cdot)$ typically rely on discrete point-selection mechanisms that alter the cardinality ($N \to M$).
Such discrete, cardinality-changing selection is non-differentiable, preventing the likelihood gradient from being directly computed through standard backpropagation.
Second, a standard element-wise $L_2$ residual in~\cref{eq:likelihood_score} is not permutation-invariant. Computing the difference between two coordinate matrices assumes a fixed point-wise correspondence, which is generally unavailable for unordered point clouds. Moreover, geometry-dependent operators may produce a dynamically varying output cardinality when applied to an intermediate estimate $\hat{\mathbf{x}}_0$, so the cardinality of $\mathcal{A}(\hat{\mathbf{x}}_0)$ may differ from that of the measurement $\mathbf{y}$ throughout the reverse process. In both cases, the residual $\mathbf{y}-\mathcal{A}(\hat{\mathbf{x}}_0)$  lacks a valid correspondence or is dimensionally incompatible, precluding the direct use of a standard element-wise $L_2$ residual.

To construct a principled posterior sampling framework for point cloud, we address the two bottlenecks through two complementary components.
First, DPS requires a differentiable path from the measurement discrepancy to the generated point coordinates, whereas many practical point-cloud operators involve discrete, cardinality-changing selection. To this end, we introduce a \textit{forward-backward decoupled routing}, which instantiates the discrete routing indices during the forward pass and holds them fixed during backpropagation. Second, we formulate the measurement likelihood using the \textit{Energy Distance}, which is permutation-invariant and remains well-defined for point clouds of unequal cardinality, requiring no point-wise correspondence between the prediction and the observation.

\subsection{Forward-Backward Decoupled Routing}
\label{sec:forward_operator}
Many practical point cloud measurement operators involve discrete, cardinality-changing selection that prevents standard differentiation through the routing decisions. We address this issue through \textit{forward-backward decoupled routing}, which decomposes the measurement operator into a discrete selection and a point projection.

At every diffusion reverse step $t$, the selection function $\mathcal{S}_{\mathcal{A}}$ first determines the retained point indices,
\begin{equation}
    \mathcal{I}_t
    =
    \mathcal{S}_{\mathcal{A}}
    \bigl(\hat{\mathbf{x}}_{0|t}\bigr),
\end{equation}
and the forward-projected estimate is obtained as
\begin{equation}
\label{eq:routing_forward}
    \mathcal{A}(\hat{\mathbf{x}}_{0|t})
    =
    \mathbf{P}_{\mathcal{I}_t}
    \hat{\mathbf{x}}_{0|t}
    =
    \mathbf{u}_t
    ,
\end{equation}
where $\mathbf{P}_{\mathcal{I}_t}$ is the binary projection matrix corresponding to the selected indices.

During backpropagation, we hold $\mathcal{I}_t$ fixed and differentiate through the instantiated projection:
\begin{equation}
\label{eq:routing_backward_xt}
    \left.
    \nabla_{\mathbf{x}_t}
    \mathcal{E}(\mathbf{u}_t,\mathbf{y})
    \right|_{\mathcal{I}_t\,\mathrm{fixed}}
    =
    \left(
    \frac{\partial \hat{\mathbf{x}}_{0|t}}
         {\partial \mathbf{x}_t}
    \right)^{\!\top}
    \mathbf{P}_{\mathcal{I}_t}^{\top}
    \nabla_{\mathbf{u}_t}
    \mathcal{E}(\mathbf{u}_t,\mathbf{y}).
\end{equation}
The routing indices are recomputed at every reverse diffusion step and held fixed only during the corresponding backward pass.
This avoids differentiation through the discrete routing decisions and provides a well-defined gradient path for measurement guidance. This routing applies to selection-based operators, whereas fully differentiable operators such as rotation are differentiated directly. For composite operators, gradients are propagated through the differentiable components and through the routing-conditioned projection for selection-based components.

\subsection{Energy Distance-Guided Diffusion Posterior Sampling}
\label{sec:energy_guidance}
In \cref{eq:likelihood_score}, a standard element-wise $L_2$ residual is not well-defined as a discrepancy for point clouds, since it assumes a fixed point-wise correspondence between unordered point clouds. Therefore, the measurement discrepancy must be permutation-invariant and remain applicable to point clouds with potentially unequal cardinalities. To this end, we introduce \textit{Energy Distance-Guided Diffusion Posterior Sampling}, which defines measurement discrepancy using the Energy Distance~\cite{rizzo2016energy}.
Specifically, we introduce the following permutation-invariant, energy-based likelihood surrogate:
\begin{equation}
\label{eq:energy_likelihood}
\tilde{p}_{\lambda}
\bigl(\mathbf{y}|\hat{\mathbf{x}}_0\bigr)
\propto
\exp\left(
-\lambda\,
\mathcal{E}\bigl(
    \mathcal{A}(\hat{\mathbf{x}}_0),
    \mathbf{y}
\bigr)
\right),
\end{equation}
where $\lambda>0$ controls the strength of measurement guidance and $\mathcal{E}$ denotes a permutation-invariant measurement discrepancy. We instantiate $\mathcal{E}$ using the Energy Distance.

For two arbitrary finite point sets $\mathbf{U}$ and $\mathbf{V}$, we first define their average pairwise distance as
\begin{equation}
    \label{eq:pairwise_distance}
    D(\mathbf{U},\mathbf{V})
    =
    \frac{1}{|\mathbf{U}||\mathbf{V}|}
    \sum_{\mathbf{u}\in\mathbf{U}}
    \sum_{\mathbf{v}\in\mathbf{V}}
    \sqrt{\|\mathbf{u}-\mathbf{v}\|_2^2 + \epsilon},
\end{equation}
where $|\cdot|$ denotes the set cardinality and $\epsilon > 0$ is a small constant that keeps the distance differentiable at $\mathbf{u}=\mathbf{v}$. Using this notation, the Energy Distance between the predicted measurement $\mathbf{X}=\mathcal{A}(\hat{\mathbf{x}}_0)$ and the observed measurement $\mathbf{Y}=\mathbf{y}$ is defined as
\begin{equation}
    \label{eq:energy_distance}
    \mathcal{E}(\mathbf{X},\mathbf{Y})
    =
    2D(\mathbf{X},\mathbf{Y})
    -
    D(\mathbf{X},\mathbf{X})
    -
    D(\mathbf{Y},\mathbf{Y}).
\end{equation}
Each term plays a distinct role in measurement guidance. The cross-set term $D(\mathbf{X},\mathbf{Y})$ aggregates interactions over all pairs of predicted and observed points, providing global attraction toward the measurement.
The self-interaction term $-D(\mathbf{X},\mathbf{X})$ induces repulsion among the predicted points, which can discourage point collapse and encourage more uniform geometric coverage.
The observation-only term $-D(\mathbf{Y},\mathbf{Y})$ is constant with respect to $\mathbf{X}$ and therefore contributes no gradient during guidance computation.

Following the denoised-likelihood approximation in DPS, the likelihood score is approximated as
\begin{equation}
    \label{eq:energy_guidance_score}
    \nabla_{\mathbf{x}_t}
    \log p(\mathbf{y}|\mathbf{x}_t)
    \approx
    -\lambda
    \nabla_{\mathbf{x}_t}
    \mathcal{E}\bigl(
        \mathcal{A}(\hat{\mathbf{x}}_{0|t}),
        \mathbf{y}
    \bigr).
\end{equation}
We absorb $\lambda$ into the timestep-dependent guidance scale $\zeta_t$ and apply adaptive gradient normalization with a damping factor $\eta$ to stabilize the magnitude of the guidance update.
The sampling procedure is summarized in Algorithm~\ref{alg:pc_dps}.

\begin{algorithm}[t]
\caption{PointDPS - Energy Distance Guidance}
\label{alg:pc_dps} 
\begin{algorithmic}[1]
\REQUIRE measurement $\mathbf{y}$, forward operator $\mathcal{A}$, score model $s_\theta$, reverse steps $T$, noise schedules $\{\alpha_t,\bar{\alpha}_t,\beta_t,\tilde{\sigma}_t\}$, step sizes $\{\zeta_t\}$, damping factor $\eta$
\STATE $\mathbf{x}_T \sim \mathcal{N}(\mathbf{0},\mathbf{I})$
\FOR{$t=T$ \textbf{down to} $1$}
    \STATE $\hat{\mathbf{s}} \leftarrow s_\theta(\mathbf{x}_t,t)$ 
    \STATE $\hat{\mathbf{x}}_{0|t} \leftarrow \frac{1}{\sqrt{\bar{\alpha}_t}}\Big(\mathbf{x}_t + (1-\bar{\alpha}_t)\hat{\mathbf{s}}\Big)$
    \STATE $\mathbf{z}\sim \mathcal{N}(\mathbf{0},\mathbf{I})$
    \STATE $\tilde{\mathbf{x}}_{t-1} \leftarrow \frac{\sqrt{\alpha_t}(1-\bar{\alpha}_{t-1})}{1-\bar{\alpha}_t}\mathbf{x}_t + \frac{\sqrt{\bar{\alpha}_{t-1}}\beta_t}{1-\bar{\alpha}_t}\hat{\mathbf{x}}_{0|t} + \tilde{\sigma}_t \mathbf{z}$
    \STATE $\mathcal I_t
    \leftarrow
    \mathcal S_{\mathcal A}(\hat{\mathbf x}_{0|t})$
    \STATE $\mathbf u_t
    \leftarrow
    \mathbf P_{\mathcal I_t}\hat{\mathbf x}_{0|t}$
    \STATE $e_t
    \leftarrow
    \mathcal E(\mathbf u_t,\mathbf y)$  \COMMENT{Energy Distance via Eq.~\ref{eq:energy_distance}}
    \STATE $\mathbf g_t
    \leftarrow
    \nabla_{\mathbf x_t} e_t
    \big|_{\mathcal I_t\,\mathrm{fixed}}$ \COMMENT{Hold $\mathcal I_t$ fixed in backward}
    \STATE $\mathbf{x}_{t-1} \leftarrow \tilde{\mathbf{x}}_{t-1} - \zeta_t \frac{\mathbf g_t}{\|\mathbf g_t\|_2 + \eta}$
\ENDFOR
\RETURN $\mathbf{x}_0$
\end{algorithmic}
\end{algorithm}

\begin{table*}[!t]
    \centering
    \setlength{\tabcolsep}{2.5pt}

    \small
        \begin{tabular}{ccc ccc ccc ccc ccc}
            \toprule
            \multirow{2}{*}{\textbf{Class}}
            & \multirow{2}{*}{\textbf{Setting}}
            & \multirow{2}{*}{\textbf{Method}}
            & \multicolumn{3}{c}{\textit{\textbf{Drop Global}}}
            & \multicolumn{3}{c}{\textit{\textbf{Drop Local}}}
            & \multicolumn{3}{c}{\textit{\textbf{Drop Occlusion}}}
            & \multicolumn{3}{c}{\textit{\textbf{Jitter}}} \\
            \cmidrule(lr){4-6}
            \cmidrule(lr){7-9}
            \cmidrule(lr){10-12}
            \cmidrule(lr){13-15}

            & & & CD $\downarrow$ & EMD $\downarrow$ & F $\uparrow$
            & CD $\downarrow$ & EMD $\downarrow$ & F $\uparrow$
            & CD $\downarrow$ & EMD $\downarrow$ & F $\uparrow$
            & CD $\downarrow$ & EMD $\downarrow$ & F $\uparrow$ \\
            \midrule

            \rowcolor{gray!20}\cellcolor{white}\multirow{8}{*}{Chair}
            & Supervised

            & SVDFormer / PD-LTS
            & 0.272 & 0.800 & 0.5480
            & 0.290 & 1.303 & 0.5468
            & 0.380 & 2.422 & 0.5132
            & 0.333 & 0.410 & 0.4432 \\

            \cmidrule(lr){2-15}

            & \multirow{7}{*}{Zero-shot}
            & ADMM-TV
            & 1.842 & 4.344 & 0.2848
            & 1.716 & 1.737 & \underline{0.3776}
            & 5.745 & 2.608 & 0.3300
            & 0.658 & 0.275 & 0.2241 \\

            &
            & PnP-ADMM
            & 1.232 & 4.309 & 0.2740
            & 1.245 & \underline{1.717} & 0.3663
            & 4.243 & \underline{2.591} & \underline{0.3328}
            & \underline{0.623} & \underline{0.116} & \underline{0.2331} \\

            &
            & CSGM
            & 1.062 & 2.664 & 0.2135
            & \underline{1.136} & 2.508 & 0.2039
            & \underline{2.277} & 2.642 & 0.1974
            & 1.116 & 2.691 & 0.1824 \\

            &
            & SDEdit
            & 6.360 & 2.440 & 0.0750
            & 6.645 & 2.773 & 0.0740
            & 8.310 & 4.369 & 0.0640
            & 2.676 & 1.139 & 0.1240 \\

            &
            & DDRM
            & \underline{0.535} & \textbf{0.783} & \underline{0.3030}
            & - & - & -
            & - & - & -
            & 0.709 & 0.161 & 0.1940 \\

            &
            & \rev{NSDS}
            & \rev{4.738} & \rev{5.757} & \rev{0.2247} & \rev{4.676} & \rev{5.692} & \rev{0.2432} & \rev{5.767} & \rev{6.027} & \rev{0.2279} & \rev{4.093} & \rev{5.351} & \rev{0.1438} \\

            &
            & Ours
            & \textbf{0.516} & \underline{0.846} & \textbf{0.3417}
            & \textbf{0.397} & \textbf{0.140} & \textbf{0.3967}
            & \textbf{0.755} & \textbf{0.595} & \textbf{0.3674}
            & \textbf{0.507} & \textbf{0.111} & \textbf{0.2564} \\

            \midrule

            \rowcolor{gray!20}\cellcolor{white}\multirow{8}{*}{Plane}
            & Supervised

            & SVDFormer / PD-LTS
            & 0.122 & 0.521 & 0.8325
            & 0.143 & 0.824 & 0.8254
            & 0.227 & 1.809 & 0.7943
            & 0.142 & 0.261 & 0.7854 \\

            \cmidrule(lr){2-15}

            & \multirow{7}{*}{Zero-shot}
            & ADMM-TV
            & 0.354 & 2.347 & 0.6004
            & 0.588 & \underline{0.865} & \underline{0.6779}
            & 2.789 & \underline{1.346} & 0.6019
            & \underline{0.245} & 0.111 & \underline{0.5561} \\

            &
            & PnP-ADMM
            & 0.309 & 2.367 & 0.5728
            & \underline{0.466} & 0.890 & 0.6744
            & 2.729 & 1.597 & \underline{0.6165}
            & 0.266 & \textbf{0.055} & 0.5453 \\

            &
            & CSGM
            & 0.501 & 1.749 & 0.4247
            & 0.556 & 1.699 & 0.4054
            & \underline{1.094} & 1.654 & 0.4064
            & 0.519 & 1.719 & 0.3943 \\

            &
            & SDEdit
            & 3.190 & 1.861 & 0.2710
            & 3.295 & 2.004 & 0.2680
            & 4.016 & 3.096 & 0.2460
            & 1.944 & 1.062 & 0.3300 \\

            &
            & DDRM
            & \textbf{0.232} & \textbf{0.460} & \underline{0.6420}
            & - & - & -
            & - & - & -
            & 0.324 & 0.090 & 0.4870 \\

            &
            & \rev{NSDS}
            & \rev{2.392} & \rev{3.841} & \rev{0.4867} & \rev{2.423} & \rev{3.823} & \rev{0.5056} & \rev{3.080} & \rev{4.088} & \rev{0.4777} & \rev{2.163} & \rev{3.591} & \rev{0.3930} \\

            &
            & Ours
            & \underline{0.248} & \underline{0.514} & \textbf{0.6523}
            & \textbf{0.193} & \textbf{0.072} & \textbf{0.7146}
            & \textbf{0.491} & \textbf{0.547} & \textbf{0.6576}
            & \textbf{0.236} & \underline{0.059} & \textbf{0.6092} \\

            \midrule

            \rowcolor{gray!20}\cellcolor{white}\multirow{8}{*}{Car}
            & Supervised

            & SVDFormer / PD-LTS
            & 0.355 & 0.808 & 0.4363
            & 0.362 & 1.139 & 0.4394
            & 0.405 & 2.454 & 0.4163
            & 0.394 & 0.170 & 0.3464 \\

            \cmidrule(lr){2-15}

            & \multirow{7}{*}{Zero-shot}
            & ADMM-TV
            & 1.189 & 3.892 & \underline{0.2810}
            & 1.252 & 1.631 & \textbf{0.3651}
            & 3.693 & 2.158 & \underline{0.3213}
            & 0.657 & 0.274 & 0.2116 \\

            &
            & PnP-ADMM
            & 0.927 & 3.970 & 0.2635
            & \underline{0.923} & \underline{1.620} & 0.3498
            & 3.142 & 2.523 & 0.3186
            & \underline{0.605} & \underline{0.110} & \underline{0.2267} \\

            &
            & CSGM
            & 1.038 & 2.034 & 0.1609
            & 1.056 & 1.954 & 0.1598
            & \underline{1.265} & \underline{2.016} & 0.1573
            & 1.055 & 2.053 & 0.1499 \\

            &
            & SDEdit
            & 2.055 & 1.518 & 0.1210
            & 2.222 & 2.079 & 0.1180
            & 3.261 & 5.344 & 0.1020
            & 1.339 & 0.789 & 0.1500 \\

            &
            & DDRM
            & \underline{0.534} & \textbf{0.764} & 0.2940
            & - & - & -
            & - & - & -
            & 0.656 & 0.153 & 0.2000 \\

            &
            & \rev{NSDS}
            & \rev{1.625} & \rev{2.642} & \rev{0.2633} & \rev{1.569} & \rev{2.572} & \rev{0.2884} & \rev{1.799} & \rev{2.952} & \rev{0.2722} & \rev{1.616} & \rev{2.471} & \rev{0.1696} \\

            &
            & Ours
            & \textbf{0.513} & \underline{0.822} & \textbf{0.3014}
            & \textbf{0.433} & \textbf{0.126} & \underline{0.3517}
            & \textbf{0.533} & \textbf{0.324} & \textbf{0.3309}
            & \textbf{0.519} & \textbf{0.107} & \textbf{0.2577} \\

            \bottomrule
        \end{tabular}%
    \caption{
        Quantitative comparison with baselines on ShapeNet. Bold and underlined values indicate the best and second-best results among the zero-shot methods. Supervised references (shaded), namely SVDFormer for Drop Global, Drop Local, and Drop Occlusion and PD-LTS for Jitter, are shown only as an upper reference, not as directly comparable baselines.
    }
    \label{tab:main_table}
\end{table*}

\section{Experiments}

\subsection{Experimental Settings}
\label{sec:exp_settings}
We evaluate our method on the test set of the ShapeNet dataset~\cite{chang2015shapenet} and the real-scanned point cloud dataset introduced by USSPA~\cite{ma2023usspa}.
For all experiments, the ground-truth point cloud ($\mathbf{x}_0$) is uniformly sampled to $2048$ points.
We normalize all point clouds across the entire dataset using the pre-processing introduced in PointFlow~\cite{yang2019pointflow}.
For our generative prior, we train category-specific DiT-3D~\cite{mo2023dit} models configured with the S/4 architecture \rev{(training details in the \textit{suppl.})}.
We adopt DiT-3D because it operates directly on 3D point coordinates, \rev{which suits coordinate-space guidance}.

\noindent
\textbf{Operators.}
The measurement operators are specified as follows: 
(i) \textit{Drop global}: We discard a subset of points based on pre-defined indices.
(ii) \textit{Drop local}: We drop a fixed number of nearest neighbors around pre-defined cluster centers to simulate local missing regions. 
(iii) \textit{Drop occlusion}: We randomly sample a viewpoint outside the object and remove a prescribed fraction of points farthest from the viewpoint following PoinTr~\cite{yu2021pointr}.
(iv) \textit{Jitter}: We perturb the point coordinates by adding Gaussian noise. 

\noindent \textbf{Metrics.}
Following standard evaluation protocols in point cloud processing~\cite{yuan2018pcn, yang2024syn}, we evaluate performance using Chamfer Distance (CD), Earth Mover's Distance (EMD), and F-Score.
CD and EMD are reported in units of $\times10^{-3}$ and $\times10^{-2}$.

\noindent \textbf{Baselines.}
We compare against methods that, like ours, solve the inverse problem from a known forward operator without task-specific training. This criterion admits classical optimization solvers such as ADMM-TV and PnP-ADMM~\cite{chan2016plug}, the generative-prior solver CSGM~\cite{bora2017compressed}, and the diffusion-based solver DDRM~\cite{kawar2022denoising}. We additionally include SDEdit~\cite{meng2022sdedit} as a prior-only diffusion baseline initialized from the corrupted observation\rev{, and NSDS~\cite{cheng2023null}, which estimates the subsampling from nearest-neighbor correspondences}. DDRM is evaluated only for operators admitting a fixed linear forward operator. For a fair comparison, SDEdit\rev{, NSDS,} and DDRM use the same DiT-3D checkpoint as PointDPS. We further report results for SVDFormer~\cite{zhu2023svdformer} and PD-LTS~\cite{mao2024denoising} as operator-specific \textit{supervised references}. \rev{Each is trained per operator on corrupted-clean pairs from the training set, with details in the \textit{suppl.}}

\begin{figure*}[t]
    \centering
    \includegraphics[width=1.0\textwidth]{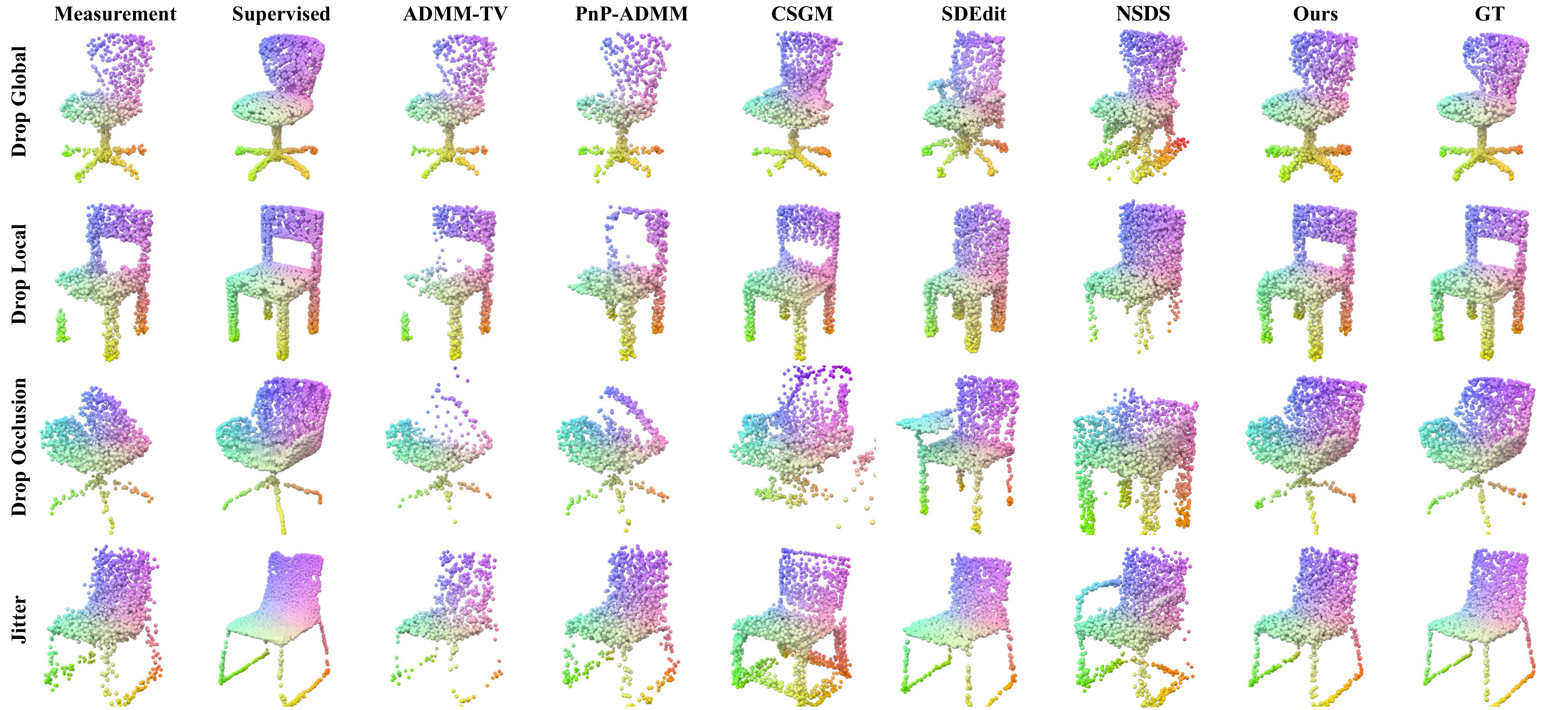}
    \caption{
        Qualitative comparison with baselines on ShapeNet. For supervised methods, we report PD-LTS for Jitter and SVDFormer for all other corruptions.
    }
    \label{fig:qual}
\end{figure*}
\subsection{Experimental Results}

\noindent
\textbf{Quantitative Results.}
As shown in \cref{tab:main_table}, we quantitatively compare our PointDPS against established baselines across three categories: chair, airplane, and car. Overall, PointDPS outperforms the zero-shot baselines across most metrics. We include the supervised methods only as references, since they are trained separately for each degradation and are not directly comparable to our operator-driven setting. Among the zero-shot baselines, DDRM is competitive on \textit{Drop Global} but is inapplicable to \textit{Drop Local} and \textit{Drop Occlusion}, as it requires a fixed linear measurement, whereas PointDPS handles all operators within a single framework. Notably, under heavy information loss such as \textit{Drop Local} and \textit{Drop Occlusion}, PointDPS even surpasses the supervised references in EMD, reflecting the well-distributed reconstruction induced by the repulsive term in~\cref{eq:energy_distance}. Crucially, PointDPS attains strong reconstruction across all four operators with a single prior, by changing only the forward operator and without task-specific retraining. Beyond ShapeNet, we evaluate on the real-scanned USSPA dataset (\cref{tab:main_table_usspa}). In the in-domain setting, PointDPS achieves the best results among the zero-shot methods on almost all operators and metrics, confirming that its advantages carry over from synthetic data to real scans. More importantly, under cross-dataset transfer, where the ShapeNet-trained prior is applied to USSPA without any fine-tuning, PointDPS maintains its advantage over the zero-shot baselines. These results show that PointDPS generalizes beyond its training distribution and operates directly on real-world measurements. \rev{We additionally compare PointDPS with the zero-shot completion methods ComPC~\cite{huang2025compc} and GenPC~\cite{li2025genpc} on chair \textit{Drop Occlusion}, where it outperforms both in every metric (\cref{tab:zs_completion}).}

\begin{table}[t]
    \revcolor
    \centering
    \small
    \setlength{\tabcolsep}{6pt}
    \renewcommand{\arraystretch}{0.92}
    \begin{tabular}{@{}lccc@{}}
        \toprule
        Chair, \textit{\textbf{Drop Occlusion}} & CD $\downarrow$ & EMD $\downarrow$ & F $\uparrow$ \\
        \midrule
        ComPC & 9.469 & 4.847 & 0.1270 \\
        GenPC & 3.511 & 3.717 & 0.1620 \\
        PointDPS & \textbf{0.754} & \textbf{0.595} & \textbf{0.3674} \\
        \bottomrule
    \end{tabular}
    \caption{\rev{Comparison with zero-shot completion methods.}}
    \label{tab:zs_completion}
\end{table}

\begin{table*}[t]
    \centering
    \setlength{\tabcolsep}{2.5pt}
    \renewcommand{\arraystretch}{0.95}

    \small
        \begin{tabular}{@{}ccc ccc ccc ccc ccc@{}}
            \toprule
            \multirow{2}{*}{\textbf{Class}}
            & \multirow{2}{*}{\textbf{Setting}}
            & \multirow{2}{*}{\textbf{Method}}
            & \multicolumn{3}{c}{\textit{\textbf{Drop Global}}}
            & \multicolumn{3}{c}{\textit{\textbf{Drop Local}}}
            & \multicolumn{3}{c}{\textit{\textbf{Drop Occlusion}}}
            & \multicolumn{3}{c}{\textit{\textbf{Jitter}}} \\
            \cmidrule(lr){4-6}
            \cmidrule(lr){7-9}
            \cmidrule(lr){10-12}
            \cmidrule(lr){13-15}

            & &
            & CD $\downarrow$ & EMD $\downarrow$ & F $\uparrow$
            & CD $\downarrow$ & EMD $\downarrow$ & F $\uparrow$
            & CD $\downarrow$ & EMD $\downarrow$ & F $\uparrow$
            & CD $\downarrow$ & EMD $\downarrow$ & F $\uparrow$ \\
            \midrule

            \multicolumn{15}{l}{
                \textbf{\textit{In-domain evaluation (US)}}
            } \\
            \midrule
            
            \rowcolor{gray!20}\cellcolor{white}\multirow{5}{*}{Chair}
            & Supervised
            & SVDFormer / PD-LTS
            & 0.240 & 0.769 & 0.6042
            & 0.230 & 1.191 & 0.6078
            & 0.268 & 2.312 & 0.5838
            & 0.322 & 0.458 & 0.4708 \\

            \cmidrule(lr){2-15}

            & \multirow{4}{*}{Zero-shot}
            & CSGM
            & 1.479 & 2.611 & 0.1996
            & \underline{1.651} & 2.525 & \underline{0.1915}
            & \underline{2.296} & \underline{2.631} & \underline{0.1855}
            & 1.562 & 2.612 & 0.1791 \\

            &
            & SDEdit
            & 3.977 & 1.665 & 0.1731
            & 4.109 & \underline{1.906} & 0.1528
            & 6.532 & 3.635 & 0.0856
            & 0.573 & 0.546 & \textbf{0.3771} \\

            &
            & DDRM
            & \underline{0.363} & \underline{0.861} & \underline{0.3922}
            & - & - & -
            & - & - & -
            & \underline{0.505} & \underline{0.129} & 0.2683 \\

            &
            & Ours
            & \textbf{0.326} & \textbf{0.796} & \textbf{0.4513}
            & \textbf{0.284} & \textbf{0.114} & \textbf{0.4971}
            & \textbf{0.487} & \textbf{0.458} & \textbf{0.4691}
            & \textbf{0.382} & \textbf{0.097} & \underline{0.3443} \\

            \midrule
            \multicolumn{15}{l}{
                \textbf{\textit{Cross-dataset evaluation (SN$\rightarrow$US)}}
            } \\
            \midrule

            \multirow{4}{*}{Chair}

            & \multirow{4}{*}{Zero-shot}
            & CSGM
            & 0.989 & 2.224 & 0.2519
            & \underline{0.942} & \underline{1.992} & \underline{0.2544}
            & \underline{1.707} & \underline{2.134} & \underline{0.2451}
            & 1.039 & 2.255 & 0.2206 \\

            &
            & SDEdit
            & 5.009 & 2.004 & 0.0912
            & 5.340 & 2.254 & 0.0876
            & 6.998 & 3.918 & 0.0721
            & 2.039 & 0.946 & 0.1611 \\
            
            &
            & DDRM
            & \underline{0.428} & \underline{0.757} & \underline{0.3447}
            & - & - & -
            & - & - & -
            & \underline{0.615} & \underline{0.146} & \underline{0.2254} \\
            
            &
            & Ours
            & \textbf{0.378} & \textbf{0.728} & \textbf{0.3941}
            & \textbf{0.348} & \textbf{0.131} & \textbf{0.4441}
            & \textbf{0.959} & \textbf{0.682} & \textbf{0.3993}
            & \textbf{0.439} & \textbf{0.101} & \textbf{0.2921} \\

            \bottomrule
        \end{tabular}%
    \caption{
        Quantitative comparison on the USSPA real-scene dataset under in-domain and cross-dataset evaluation settings. Cross-dataset evaluation denotes training on ShapeNet (SN) and testing on USSPA real-scene dataset (US) without fine-tuning.
        \textbf{Bold} and \underline{underlined} values indicate the best and second-best zero-shot results within each setting, respectively.
    }
    \label{tab:main_table_usspa}
\end{table*}

\noindent
\textbf{Qualitative Results.}
As shown in~\cref{fig:qual}, PointDPS reconstructs faithfully across different corruption types. ADMM-TV and PnP-ADMM struggle to recover large missing regions without a category-specific generative prior. CSGM partially fills the missing geometry using its generative prior, but its non-convex latent optimization and restriction to the generator range can lead to geometric collapse or a plausible shape inconsistent with the observation. 
In contrast, PointDPS combines the diffusion prior with measurement guidance to recover missing structures while remaining consistent with the observed geometry, producing reconstructions visually competitive with the operator-specific supervised references. Additional quantitative and qualitative results are provided in the \rev{\textit{suppl.}}

\subsection{Analysis}

\begin{table}[t]
    \centering
    \small
    \setlength{\tabcolsep}{4pt}
    \renewcommand{\arraystretch}{0.92}

    \begin{tabular}{@{}lccc@{}}
        \toprule
        \textbf{Method}
        & CD $\downarrow$ & EMD $\downarrow$ & F-Score $\uparrow$ \\
        \midrule

        CS-divergence
        & \rev{0.456} & \underline{\rev{0.458}} & \rev{0.4212} \\

        Sinkhorn divergence
        & \underline{\rev{0.447}} & \rev{0.875} & \underline{\rev{0.4357}} \\

        Chamfer distance
        & \rev{0.555} & \rev{3.256} & \rev{0.4298} \\

        Energy Distance
        & \textbf{0.445} & \textbf{0.355} & \textbf{0.4365} \\

        \bottomrule
    \end{tabular}
    \caption{
    Ablation of the measurement discrepancy $\mathcal{E}$, averaged over three ShapeNet
    classes and four corruptions. \textbf{Bold} and \underline{underlined} denote the best
    and second best.
    }
    \label{tab:ablation_measurement_likelihood}
\end{table}

\noindent
\textbf{Ablation of Measurement Discrepancy.}
We compare Energy Distance with three permutation-invariant set discrepancies: Cauchy-Schwarz divergence, Sinkhorn divergence, and Chamfer distance. For comparison, we replace only $\mathcal{E}$ in Eq.~\ref{eq:energy_likelihood} while keeping all other components, including the normalized guidance schedule $\zeta_t$, fixed. As shown in \cref{tab:ablation_measurement_likelihood}, Energy Distance achieves the best average performance across all metrics. Chamfer guidance attains reasonable CD and F-Score but a substantially worse EMD, consistent with the sparse and non-uniform point coverage induced by nearest-neighbor matching. CS and Sinkhorn also underperform Energy Distance, particularly in EMD. \rev{The qualitative results in the \textit{suppl.}} further show that Energy Distance reconstructs coherent chair legs with more uniform point density, whereas Chamfer Distance produces sparse coverage. This observation is consistent with the EMD results and with the
intended effect of the self-repulsion term in Energy Distance~\cref{eq:energy_distance}. Moreover, unlike CS and Sinkhorn, Energy Distance requires no discrepancy-specific bandwidth or entropic regularization parameter. We therefore adopt Energy Distance as our measurement discrepancy.

\begin{figure}[!t]
    \centering
    \includegraphics[width=\columnwidth]{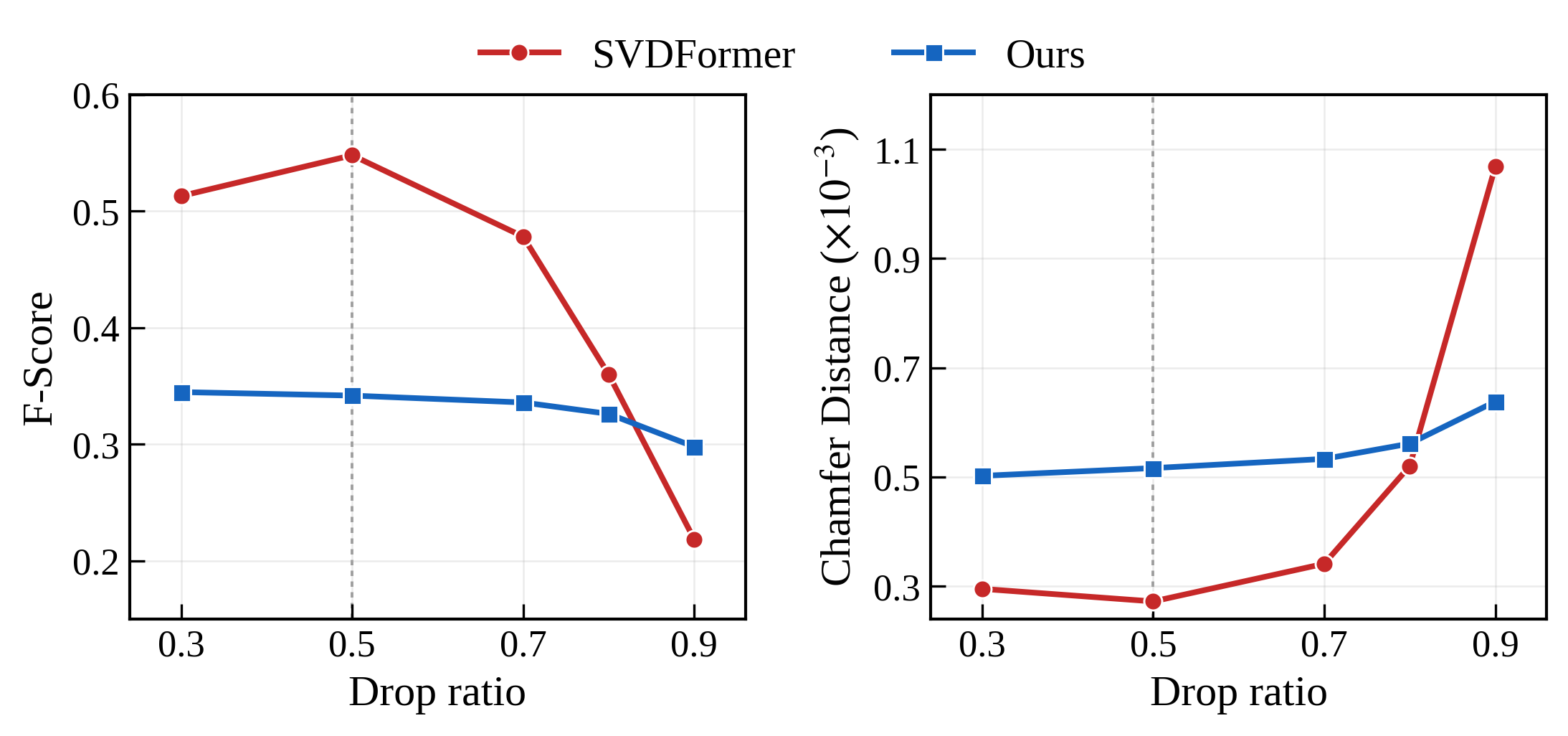}
    \caption{
        Robustness to drop-ratio mismatch for the \textit{Drop Global} operator. The dashed vertical line at $r=0.5$ marks the matched setting, corresponding to the assumed ratio $\hat{r}=0.5$ for PointDPS and the training ratio for SVDFormer.
    }
    \label{fig:approximated_operator_graph}
\end{figure}
\noindent
\textbf{Robustness to an Approximated Forward Operator.} We evaluate the robustness of PointDPS when the parameters of the forward operator are approximated, using the \textit{Drop Global} operator on the chair category of ShapeNet.
The measurements are generated with varying actual drop ratios, whereas PointDPS performs sampling using a fixed assumed ratio of $\hat{r}=0.5$.
For comparison, SVDFormer is trained on measurements generated with $r=0.5$. %
As shown in \cref{fig:approximated_operator_graph}, SVDFormer performs best near its training ratio but degrades as the actual drop ratio deviates from $0.5$. In contrast, PointDPS maintains relatively stable reconstruction performance across a broad range of drop ratios, surpassing SVDFormer once the true ratio differs from its training value. These results demonstrate that PointDPS remains robust when using an approximated forward operator, without retraining.

\begin{table}[t]
    \centering
    \setlength{\tabcolsep}{1.5pt}
    \renewcommand{\arraystretch}{0.9}
    \small

    \begin{tabular}{@{}lcccccc@{}}
        \toprule
        \multirow{2}{*}{\textbf{Method}}
        & \multicolumn{3}{c}{\textit{\textbf{Occlusion}} $\circ$ \textit{\textbf{Global}}}
        & \multicolumn{3}{c}{\textit{\textbf{Occlusion}} $\circ$ \textit{\textbf{Rotation}}} \\
        \cmidrule(lr){2-4}
        \cmidrule(lr){5-7}

        & CD $\downarrow$ & EMD $\downarrow$ & F-Score $\uparrow$
        & CD $\downarrow$ & EMD $\downarrow$ & F-Score $\uparrow$ \\
        \midrule

        CSGM
        & 2.149 & 2.594 & 0.1995
        & 2.168 & 2.590 & 0.2026 \\

        \shortstack[l]{SVDFormer}
        & 0.424 & 2.294 & 0.4873
        & 0.685 & 2.680 & 0.4010 \\

        \shortstack[l]{SVDFormer*}
        & 3.599 & 3.538 & 0.4716
        & 5.883 & 3.882 & 0.1467 \\

        PointDPS
        & 1.044 & 1.400 & 0.2867
        & 0.785 & 0.600 & 0.3670 \\

        \bottomrule
    \end{tabular}
    \caption
    {
        \rev{Evaluation under composite operators, where \textsuperscript{*} denotes SVDFormer trained on a mismatched operator.}
    }
    \label{tab:composite_measurements}
\end{table}

\begin{table}[t]
    \centering
    \renewcommand{\arraystretch}{0.92}
    \small

    \begin{tabular}{@{}lcccc@{}}
        \toprule
        \textbf{Method}
        & \textbf{Training}
        & \textbf{Test}
        & CD $\downarrow$
        & EMD $\downarrow$ \\
        \midrule

        SVDFormer
        & \textit{Occlusion} & \textit{Occlusion}
        & \textbf{0.380} & 2.422 \\

        SVDFormer
        & \textit{Global} & \textit{Occlusion}
        & 3.341 & 3.541 \\

        SVDFormer
        & \textit{Local} & \textit{Occlusion}
        & 0.762 & 2.900 \\

        PointDPS
        & - & \textit{Occlusion}
        & 0.755 & \textbf{0.595} \\
        \bottomrule
    \end{tabular}

    \caption{
    \rev{Evaluation under train-test operator mismatch.}
    }
    \label{tab:operator_mismatch}
\end{table}

\noindent
\textbf{Operator Flexibility under Complex Measurements.}
To evaluate robustness under more complex measurement processes, we compose two forward operators as $\mathcal{C}=\mathcal{A}\circ\mathcal{B}$, where $\mathcal{B}$ is applied first, followed by $\mathcal{A}$.
We consider two compositions: \textit{Drop Occlusion} $\circ$ \textit{Drop Global} and \textit{Drop Occlusion} $\circ$ \textit{Rotation}. The rotation operator transforms each point cloud using a random rotation matrix $\mathbf{R}\in SO(3)$, with a randomly sampled axis and an angle uniformly drawn from $[-45^\circ,45^\circ]$.
For SVDFormer, we evaluate both models trained on the corresponding composite degradation and mismatched models trained only on \textit{Drop Global} and \textit{Drop Occlusion}, respectively.
As shown in \cref{tab:composite_measurements}, although the operator-specific SVDFormer obtains better CD and F-Score when trained for each composite degradation, its performance deteriorates under operator mismatch. These results demonstrate the operator flexibility of PointDPS under composite measurements.

To further evaluate effect of train-test operator mismatch, we evaluate all methods on Drop Occlusion while varying the operator used to train SVDFormer. As shown in \cref{tab:operator_mismatch}, the matched SVDFormer model trained on \textit{Drop Occlusion} achieves the best CD, whereas its performance degrades when trained on \textit{Drop Global} or \textit{Drop Local}. In contrast, PointDPS requires no operator-specific training and outperforms the mismatched SVDFormer in both CD and EMD. Additional results including \rev{the self-repulsion ablation, joint and unseen-category priors,} diversity analysis, failure cases, and limitations, are provided in the \rev{\textit{suppl.}}

\section{Conclusion}
We introduced \textit{PointDPS}, a diffusion posterior sampling framework for inverse problems on 3D point clouds. It addresses two core challenges. Selection-based measurements obstruct gradient-based guidance, and permutation invariance makes element-wise likelihoods ill-posed. Our forward-backward decoupled routing enables stable guidance under cardinality-changing operators, while an Energy Distance-based likelihood provides permutation-consistent guidance that promotes coverage and discourages point congestion. As a result, a single pre-trained prior solves a range of inverse problems, including composed and inaccurately specified operators, by changing only the forward operator, and transfers across datasets without retraining. \rev{PointDPS assumes known operator parameters, which can be hard to obtain for local dropouts such as specular reflections, as noted in the \textit{suppl.}}

\section*{\rev{Acknowledgments}}
\rev{This work was supported by the Institute of Information \& Communications Technology Planning \& Evaluation (IITP) grant funded by the Korea government (MSIT) (IITP-2027-RS-2026-25617720, AI Star Fellowship Support Program). This work was supported by the Ministry of Education of the Republic of Korea and the National Research Foundation of Korea (NRF-2026S1A5C3A01023028). This research was supported by the Culture, Sports and Tourism R\&D Program, funded by the Ministry of Culture, Sports and Tourism, through the Korea Culture Technology Planning and Evaluation Institute, an affiliated institute of the Korea Creative Content Agency in 2026 (Project Name: Development of Outpainting AI and spatial expansion technology for utilizing archive video contents, Project Number: RS-2026-25519568, Contribution Rate: 33\%).}

\bibliography{aaai2027}

@article{daras2024survey,
  title={A survey on diffusion models for inverse problems},
  author={Daras, Giannis and Chung, Hyungjin and Lai, Chieh-Hsin and Mitsufuji, Yuki and Ye, Jong Chul and Milanfar, Peyman and Dimakis, Alexandros G and Delbracio, Mauricio},
  journal={arXiv preprint arXiv:2410.00083},
  year={2024}
}

@inproceedings{
    chung2023diffusion,
    title={Diffusion Posterior Sampling for General Noisy Inverse Problems},
    author={Hyungjin Chung and Jeongsol Kim and Michael Thompson Mccann and Marc Louis Klasky and Jong Chul Ye},
    booktitle={The Eleventh International Conference on Learning Representations },
    year={2023},
    url={https://openreview.net/forum?id=OnD9zGAGT0k}
}

@article{efron2011tweedie,
  title={Tweedie’s formula and selection bias},
  author={Efron, Bradley},
  journal={Journal of the American Statistical Association},
  volume={106},
  number={496},
  pages={1602--1614},
  year={2011},
  publisher={Taylor \& Francis}
}

@article{kim2021noise2score,
  title={Noise2score: tweedie’s approach to self-supervised image denoising without clean images},
  author={Kim, Kwanyoung and Ye, Jong Chul},
  journal={Advances in Neural Information Processing Systems},
  volume={34},
  pages={864--874},
  year={2021}
}

@inproceedings{bora2017compressed,
  title={Compressed sensing using generative models},
  author={Bora, Ashish and Jalal, Ajil and Price, Eric and Dimakis, Alexandros G},
  booktitle={International conference on machine learning},
  pages={537--546},
  year={2017},
  organization={PMLR}
}

@inproceedings{yuan2018pcn,
  title={Pcn: Point completion network},
  author={Yuan, Wentao and Khot, Tejas and Held, David and Mertz, Christoph and Hebert, Martial},
  booktitle={2018 international conference on 3D vision (3DV)},
  pages={728--737},
  year={2018},
  organization={IEEE}
}

@article{chan2016plug,
  title={Plug-and-play ADMM for image restoration: Fixed-point convergence and applications},
  author={Chan, Stanley H and Wang, Xiran and Elgendy, Omar A},
  journal={IEEE Transactions on Computational Imaging},
  volume={3},
  number={1},
  pages={84--98},
  year={2016},
  publisher={IEEE}
}

@article{chang2015shapenet,
  title={Shapenet: An information-rich 3d model repository},
  author={Chang, Angel X and Funkhouser, Thomas and Guibas, Leonidas and Hanrahan, Pat and Huang, Qixing and Li, Zimo and Savarese, Silvio and Savva, Manolis and Song, Shuran and Su, Hao and others},
  journal={arXiv preprint arXiv:1512.03012},
  year={2015}
}

@article{mo2023dit,
  title={Dit-3d: Exploring plain diffusion transformers for 3d shape generation},
  author={Mo, Shentong and Xie, Enze and Chu, Ruihang and Hong, Lanqing and Niessner, Matthias and Li, Zhenguo},
  journal={Advances in neural information processing systems},
  volume={36},
  pages={67960--67971},
  year={2023}
}

@inproceedings{yang2019pointflow,
  title={Pointflow: 3d point cloud generation with continuous normalizing flows},
  author={Yang, Guandao and Huang, Xun and Hao, Zekun and Liu, Ming-Yu and Belongie, Serge and Hariharan, Bharath},
  booktitle={Proceedings of the IEEE/CVF international conference on computer vision},
  pages={4541--4550},
  year={2019}
}

@inproceedings{shu20193d,
  title={3d point cloud generative adversarial network based on tree structured graph convolutions},
  author={Shu, Dong Wook and Park, Sung Woo and Kwon, Junseok},
  booktitle={Proceedings of the IEEE/CVF international conference on computer vision},
  pages={3859--3868},
  year={2019}
}

@article{jalal2021robust,
  title={Robust compressed sensing MRI with deep generative priors},
  author={Jalal, Ajil and Arvinte, Marius and Daras, Giannis and Price, Eric and Dimakis, Alexandros G and Tamir, Jon},
  journal={Advances in neural information processing systems},
  volume={34},
  pages={14938--14954},
  year={2021}
}

@inproceedings{song2021score,
    title	= {Score-based generative modeling through stochastic differential equations},
    author	= {Yang Song and Jascha Sohl-dickstein and Diederik P. Kingma and Abhishek Kumar and Stefano Ermon and Ben Poole},
    year={2021},
    booktitle = {International Conference on Learning Representations},
    URL={https://openreview.net/forum?id=PxTIG12RRHS}
}

@inproceedings{song2023pseudoinverse,
  title={Pseudoinverse-guided diffusion models for inverse problems},
  author={Song, Jiaming and Vahdat, Arash and Mardani, Morteza and Kautz, Jan},
  booktitle={International conference on learning representations},
  year={2023}
}

@article{kawar2022denoising,
  title={Denoising diffusion restoration models},
  author={Kawar, Bahjat and Elad, Michael and Ermon, Stefano and Song, Jiaming},
  journal={Advances in neural information processing systems},
  volume={35},
  pages={23593--23606},
  year={2022}
}

@article{rudin1992nonlinear,
  title={Nonlinear total variation based noise removal algorithms},
  author={Rudin, Leonid I and Osher, Stanley and Fatemi, Emad},
  journal={Physica D: nonlinear phenomena},
  volume={60},
  number={1-4},
  pages={259--268},
  year={1992},
  publisher={Elsevier}
}

@inproceedings{asim2020invertible,
  title={Invertible generative models for inverse problems: mitigating representation error and dataset bias},
  author={Asim, Muhammad and Daniels, Max and Leong, Oscar and Ahmed, Ali and Hand, Paul},
  booktitle={International conference on machine learning},
  pages={399--409},
  year={2020},
  organization={PMLR}
}

@article{ho2020denoising,
  title={Denoising diffusion probabilistic models},
  author={Ho, Jonathan and Jain, Ajay and Abbeel, Pieter},
  journal={Advances in neural information processing systems},
  volume={33},
  pages={6840--6851},
  year={2020}
}

@inproceedings{rezende2015variational,
  title={Variational inference with normalizing flows},
  author={Rezende, Danilo and Mohamed, Shakir},
  booktitle={International conference on machine learning},
  pages={1530--1538},
  year={2015},
  organization={PMLR}
}

@inproceedings{qi2017pointnet,
  title={Pointnet: Deep learning on point sets for 3d classification and segmentation},
  author={Qi, Charles R and Su, Hao and Mo, Kaichun and Guibas, Leonidas J},
  booktitle={Proceedings of the IEEE conference on computer vision and pattern recognition},
  pages={652--660},
  year={2017}
}

@inproceedings{zhou20213d,
  title={3d shape generation and completion through point-voxel diffusion},
  author={Zhou, Linqi and Du, Yilun and Wu, Jiajun},
  booktitle={Proceedings of the IEEE/CVF international conference on computer vision},
  pages={5826--5835},
  year={2021}
}

@inproceedings{zeng2022lion,
    title={LION: Latent Point Diffusion Models for 3D Shape Generation},
        author={Xiaohui Zeng and Arash Vahdat and Francis Williams and Zan Gojcic and Or Litany and Sanja Fidler and Karsten Kreis},
        booktitle={Advances in Neural Information Processing Systems (NeurIPS)},
        year={2022}
}

@inproceedings{luo2021diffusion,
  title={Diffusion probabilistic models for 3d point cloud generation},
  author={Luo, Shitong and Hu, Wei},
  booktitle={Proceedings of the IEEE/CVF conference on computer vision and pattern recognition},
  pages={2837--2845},
  year={2021}
}

@inproceedings{yang2024syn,
  title={Syn-to-real domain adaptation for point cloud completion via part-based approach},
  author={Yang, Yunseo and Kim, Jihun and Yoon, Kuk-Jin},
  booktitle={European Conference on Computer Vision},
  pages={179--197},
  year={2024},
  organization={Springer}
}

@article{rizzo2016energy,
  title={Energy distance},
  author={Rizzo, Maria L and Sz{\'e}kely, G{\'a}bor J},
  journal={wiley interdisciplinary reviews: Computational statistics},
  volume={8},
  number={1},
  pages={27--38},
  year={2016},
  publisher={Wiley Online Library}
}

@inproceedings{lailly1983sequence,
  title={The Seismic Inverse Problem as a Sequence of before Stack Migrations.},
  author={Lailly, Patrick},
  booktitle={Conference on inverse scattering--Theory and application},
  volume={11},
  pages={206--220},
  year={1983},
  organization={Siam}
}

@article{ongie2020deep,
  title={Deep learning techniques for inverse problems in imaging},
  author={Ongie, Gregory and Jalal, Ajil and Metzler, Christopher A and Baraniuk, Richard G and Dimakis, Alexandros G and Willett, Rebecca},
  journal={IEEE Journal on Selected Areas in Information Theory},
  volume={1},
  number={1},
  pages={39--56},
  year={2020},
  publisher={IEEE}
}

@article{uhlmann2014inverse,
  title={Inverse problems: seeing the unseen},
  author={Uhlmann, Gunther},
  journal={Bulletin of Mathematical Sciences},
  volume={4},
  number={2},
  pages={209--279},
  year={2014},
  publisher={Springer}
}

@article{jin2017deep,
  title={Deep convolutional neural network for inverse problems in imaging},
  author={Jin, Kyong Hwan and McCann, Michael T and Froustey, Emmanuel and Unser, Michael},
  journal={IEEE transactions on image processing},
  volume={26},
  number={9},
  pages={4509--4522},
  year={2017},
  publisher={IEEE}
}

@article{lucas2018using,
  title={Using deep neural networks for inverse problems in imaging: beyond analytical methods},
  author={Lucas, Alice and Iliadis, Michael and Molina, Rafael and Katsaggelos, Aggelos K},
  journal={IEEE Signal Processing Magazine},
  volume={35},
  number={1},
  pages={20--36},
  year={2018},
  publisher={IEEE}
}

@inproceedings{ma2023usspa,
  title={Symmetric Shape-Preserving Autoencoder for Unsupervised Real Scene Point Cloud Completion},
  author={Ma, Changfeng and Chen, Yinuo and Guo, Pengxiao and Guo, Jie and Wang, Chongjun and Guo, Yanwen},
  booktitle={CVPR},
  pages={13560--13569},
  year={2023}
}

@inproceedings{yu2021pointr,
  title={PoinTr: Diverse Point Cloud Completion with Geometry-Aware Transformers},
  author={Yu, Xumin and Rao, Yongming and Wang, Ziyi and Liu, Zuyan and Lu, Jiwen and Zhou, Jie},
  booktitle={ICCV},
  year={2021}
}

@inproceedings{zhu2023svdformer,
  title={Svdformer: Complementing point cloud via self-view augmentation and self-structure dual-generator},
  author={Zhu, Zhe and Chen, Honghua and He, Xing and Wang, Weiming and Qin, Jing and Wei, Mingqiang},
  booktitle={Proceedings of the IEEE/CVF International Conference on Computer Vision},
  pages={14508--14518},
  year={2023}
}

@inproceedings{mao2024denoising,
  title={Denoising Point Clouds in Latent Space via Graph Convolution and Invertible Neural Network},
  author={Mao, Aihua and Yan, Biao and Ma, Zijing and He, Ying},
  booktitle={Proceedings of the IEEE/CVF Conference on Computer Vision and Pattern Recognition},
  pages={5768--5777},
  year={2024}
}

@inproceedings{cheng2023null,
  title={Null-Space Diffusion Sampling for Zero-Shot Point Cloud Completion.},
  author={Cheng, Xinhua and Zhang, Nan and Yu, Jiwen and Wang, Yinhuai and Li, Ge and Zhang, Jian},
  booktitle={IJCAI},
  pages={618--626},
  year={2023}
}

@inproceedings{huang2025compc,
 author = {Huang, Tianxin and Yan, Zhiwen and Zhao, Yuyang and Lee, Gim H},
 booktitle = {International Conference on Learning Representations},
 editor = {Y. Yue and A. Garg and N. Peng and F. Sha and R. Yu},
 pages = {51765--51784},
 title = {ComPC: Completing a 3D Point Cloud with 2D Diffusion Priors},
 url = {https://proceedings.iclr.cc/paper_files/paper/2025/file/804f1fac094d7b751410b50066da3a63-Paper-Conference.pdf},
 volume = {2025},
 year = {2025}
}

@inproceedings{li2025genpc,
  title={GenPC: zero-shot point cloud completion via 3D generative priors},
  author={Li, An and Zhu, Zhe and Wei, Mingqiang},
  booktitle={Proceedings of the Computer Vision and Pattern Recognition Conference},
  pages={1308--1318},
  year={2025}
}

@article{donoho2006compressed,
  title={Compressed sensing},
  author={Donoho, David L},
  journal={IEEE Transactions on information theory},
  volume={52},
  number={4},
  pages={1289--1306},
  year={2006},
  publisher={IEEE}
}

@inproceedings{meng2022sdedit,
  title     = {SDEdit: Guided Image Synthesis and Editing
               with Stochastic Differential Equations},
  author    = {Meng, Chenlin and He, Yutong and Song, Yang
               and Song, Jiaming and Wu, Jiajun and Zhu, Jun-Yan
               and Ermon, Stefano},
  booktitle = {International Conference on Learning Representations},
  year      = {2022}
}

\clearpage
\setcounter{section}{0}
\setcounter{figure}{0}
\setcounter{table}{0}
\setcounter{equation}{0}
\renewcommand{\thefigure}{S\arabic{figure}}
\renewcommand{\thetable}{S\arabic{table}}
\renewcommand{\theequation}{S\arabic{equation}}
\renewcommand{\thesection}{S\arabic{section}}
\twocolumn[{\begin{center}{\LARGE\bf Supplementary Material}\end{center}\vspace{1em}}]

\section{Implementation Details}
\label{sec:imple_sup}
We run PointDPS with the full $T{=}1000$-step DDPM reverse process with the pretrained DiT-3D~\cite{mo2023dit} prior. \rev{Each prior is trained only on the training split of its category for 10,000 epochs with Adam (learning rate $10^{-4}$, batch size 32) and a linear $\beta$ schedule from $10^{-4}$ to $0.02$, and all results are reported on the held-out test split. Following diffusion-based inverse problem solvers, \textit{zero-shot} refers to solving a new inverse problem by changing only the forward operator without retraining, and thus to the inverse problem, not the object category.} We set the damping factor to $\eta=10^{-8}$. \rev{We omit the term $D(\mathbf{Y},\mathbf{Y})$ of the Energy Distance in our implementation, since it does not depend on $\mathbf{X}$.}

\subsection{Baselines}
\noindent \textbf{ADMM-TV.}
To adapt the standard ADMM-TV baseline for unordered point clouds and cardinality-altering degradations, we propose the following modified objective:
\begin{equation}
    \min_x \mathcal{L}_{CD}(\mathcal{A}(\mathbf{x}), \mathbf{y}) + \lambda_{TV} \|\mathcal{D}\mathbf{x}\|_1
\end{equation}
Here, the Chamfer Distance ($\mathcal{L}_{CD}$) replaces the conventional $L_2$ residual to measure spatial consistency without requiring explicit index correspondence.
For the TV penalty, $\mathcal{D}$ acts as a discrete gradient over a $k$-nearest neighbor ($k$-NN) graph to enforce local smoothness.
Because closed-form updates are intractable for non-linear operators and $\mathcal{L}_{CD}$, we employ an inexact ADMM scheme, approximating the $\mathbf{x}$-update step via gradient descent.
Finally, the $k$-NN graph is periodically rebuilt during optimization to reflect the dynamically changing point topology.
We run $200$ outer ADMM iterations, with $5$ inner gradient-descent steps for each $\mathbf{x}$-update using a step size of $0.1$. We set the ADMM penalty to $\rho=0.01$, the TV weight to $\lambda_{\mathrm{TV}}=5\times10^{-4}$, and use a $k$-NN graph with $k=32$, rebuilt after every outer iteration. For \textit{Jitter}, we instead use $\lambda_{\mathrm{TV}}=1.5\times10^{-3}$ and $\rho=0.03$.

\noindent \textbf{PnP-ADMM}~\cite{chan2016plug}.
Similar to the ADMM-TV baseline, we formulate the objective using $\mathcal{L}_{CD}$ as the data fidelity term to handle unordered point clouds:
\begin{equation}
    \min_x \mathcal{L}_{CD}(\mathcal{A}(\mathbf{x}), \mathbf{y}) + \lambda \mathcal{R}(\mathbf{x}),
\end{equation}
where $\mathcal{R}(\mathbf{x})$ is an implicit regularization term. PnP-ADMM replaces the proximal update step with a denoiser. We employ a 3D bilateral filter for this step to smooth noise and preserve geometric structures.
We run $50$ ADMM iterations with a penalty parameter $\rho=10^{-2}$. At each ADMM iteration, the $\mathbf{x}$-subproblem is updated using Newton-CG with a full Newton step. The Newton direction is computed from Hessian-vector products using at most $50$ CG iterations, a tolerance of $10^{-4}$, and Levenberg-Marquardt damping of $10^{-3}$. We use a fixed-point relaxation factor of $0.5$ and set the bilateral filter bandwidths to $\sigma_s=\sigma_r=0.1$.

\noindent \textbf{CSGM}~\cite{bora2017compressed}
solves the inverse problem via latent space optimization. To maintain consistency for unordered point clouds, we formulate the objective using $\mathcal{L}_{CD}$:
\begin{equation}
    \min_{\mathbf{z}}
    \mathcal{L}_{CD}
    \bigl(\mathcal{A}(G(\mathbf{z})),\mathbf{y}\bigr)
    +
    \lambda\|\mathbf{z}\|_2^2.
\end{equation}
where $G$ is a pre-trained point cloud generator~\cite{shu20193d} and $\mathbf{z}$ is the latent vector. We adapt this to our 3D setting by optimizing $\mathbf{z}$ via gradient descent to find the best matching geometry for the observation $\mathbf{y}$.
We optimize latent vector $\mathbf{z}$ for $3000$ Adam steps with a learning rate of $10^{-2}$. We additionally use an $\ell_2$ latent regularizer $\lambda\|\mathbf{z}\|_2^2$ with $\lambda=10^{-4}$.

\noindent \textbf{DDRM}~\cite{kawar2022denoising} operates in the spectral domain of a fixed linear operator $\mathcal{A}$ using our DiT-3D prior, combining the predicted clean estimate $\hat{\mathbf{x}}_0$ with the measurement at each reverse step. For \textit{Jitter} ($\mathcal{A}=\mathbf{I}$) and \textit{Drop Global}, represented by a fixed binary selection matrix, the corresponding spectral decomposition is straightforward. In contrast, \textit{Drop Local} and \textit{Drop Occlusion} are geometry-dependent selection operators. Even when their sensing parameters, namely the cluster-anchor coordinates and viewpoint, are known and fixed, the selected point indices vary with the current input geometry. They therefore cannot be represented by a single fixed linear matrix with a precomputed SVD, as required by DDRM. We consequently report DDRM only for \textit{Drop Global} and \textit{Jitter}.

\noindent \textbf{SDEdit}~\cite{meng2022sdedit}
forward-noises the measurement $\mathbf{y}$ to an intermediate timestep $t_0=\alpha T$ under the DiT-3D prior and reverse-diffuses back to $0$ without any measurement guidance, relying on the prior to project the sample onto the clean manifold near $\mathbf{y}$.
We set $\alpha=0.3$ for \textit{Jitter} and $\alpha=0.5$ for the cardinality-reducing operators, for which we additionally form the $N$-point initial state by resampling $\mathbf{y}$ with small perturbations, using only the measurement itself.
Data consistency is thus enforced only through this initialization rather than an explicit guidance term.

\noindent
\textbf{SVDFormer}~\cite{zhu2023svdformer} is a supervised point cloud completion network used as the supervised reference for all operators except \textit{Jitter}. Because supervised models are specific to the training degradation, we train a separate SVDFormer for each measurement operator. Training pairs are generated by applying the corresponding measurement process to clean training shapes. At test time, all methods receive the corrupted inputs generated using the matched operator and noise realization. We follow the official architecture and training protocol, modifying only the two upsampling factors to $2\times2$ so that the network directly outputs $2048$ points.

\noindent
\textbf{PD-LTS}~\cite{mao2024denoising} is a supervised point cloud denoiser used as the reference method for the \textit{Jitter} operator, which perturbs only point coordinates while preserving point cardinality. Following the official training protocol, we train a category-specific model using the clean training shapes and the corresponding synthetic noisy inputs. All methods receive the same noisy measurement $\mathbf{y}$, generated by adding Gaussian noise with $\sigma=0.1$ in the globally normalized coordinate frame. At inference time, we use the authors' validation-time patch aggregation procedure that preserves the original cardinality and returns exactly $N$ points. In contrast, the default aggregation discards points that are not covered by any patch, reducing the cardinality. This cardinality mismatch would prevent the direct computation of EMD against the $2048$-point ground truth.

\begin{figure}[t]
    \centering
    \includegraphics[width=.99\linewidth]{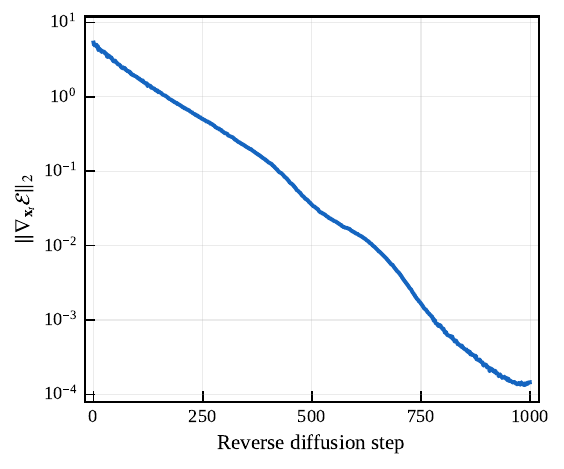}
    \caption{
        \textbf{Measurement-gradient norm over reverse diffusion steps} for the Chair category under \textit{Drop Local}. The raw gradient norm is substantially larger during the early stages of reverse sampling.
    }
    \label{fig:gradient_norm}
\end{figure}

\subsection{Details of Forward Operators}
\label{sec:forward_ops_sup}

In our experiments, we simulate various 3D sensing degradations using four distinct measurement operators.
Given a clean point cloud $\mathbf{x}_0 \in \mathbb{R}^{N \times 3}$, the measurement is generated as $\mathbf{y} = \mathcal{A}(\mathbf{x}_0) + \mathbf{n}$, where $\mathcal{A}(\cdot)$ is the specific forward operator and $\mathbf{n}$ is the measurement noise.
Throughout all experiments, we model the measurement noise as an isotropic Gaussian $\mathbf{n} \sim \mathcal{N}(0, \sigma^2 \mathbf{I})$. Unless otherwise specified, the noise scale is set to $\sigma = 0.05$.

\noindent \textbf{\textit{Drop Global}}
operator represents a uniform downsampling process, which is mathematically formulated as a linear projection.
Given a pre-defined drop ratio $p \in [0, 1]$, we uniformly and randomly sample $(1-p)N$ indices from the original $N$ points of the clean data $\mathbf{x}_0$ without replacement.
The operator then maps the dense point cloud to a sparse measurement $\mathbf{y} \in \mathbb{R}^{(1-p)N \times 3}$.
In our standard evaluation, we adopt a default drop ratio of $p=0.5$.

\noindent \textbf{\textit{Drop Local}.} 
To simulate localized missing regions, we define a nonlinear operator that removes contiguous clusters of points. Given a drop ratio $p$ and a number of clusters $K$, we first randomly allocate the total removal budget $pN$ across the $K$ clusters. We then uniformly sample $K$ anchor points from the clean point cloud to instantiate the measurement operator. The anchor coordinates and their removal budgets are retained as fixed parameters of the measurement operator and remain unchanged throughout reconstruction. For each input geometry, the operator removes the assigned number of points nearest to each anchor. Beyond these $K$ anchor coordinates, the reconstruction methods do not access the clean point cloud, the remaining removed points, or the selected indices. Because the selected indices depend on the current input geometry, the operator is nonlinear. For all experiments, we use $K=4$ and $p=0.2$.

\noindent \textbf{\textit{Drop Occlusion}} samples a viewpoint at $2.5\times$ the point cloud radius from its centroid and, given a predefined drop ratio $p$, removes the fraction $p$ of points farthest from the viewpoint, following PoinTr~\cite{yu2021pointr}.
Because the retained subset is determined by distance to the viewpoint, the selection changes with the geometry and the operator is therefore non-linear.
For all occlusion experiments we use a drop ratio of $p=0.25$.

\noindent \textbf{\textit{Jitter}}
operator simulates signal-independent coordinate perturbations (\eg, sensor inaccuracies).
Mathematically, it acts as an identity mapping, $\mathcal{A}(\mathbf{x}) = \mathbf{x}$.
The actual degradation is entirely introduced by the additive noise term $\mathbf{n}$, which is sampled from a Gaussian distribution with an elevated noise level of $\sigma = 0.1$.

\rev{\noindent \textbf{Supported Operators.} PointDPS applies to forward operators that are differentiable with respect to the retained coordinates once the selected point indices are fixed. This covers fixed and geometry-dependent selections, coordinate perturbations such as \textit{Jitter}, and their compositions. The operator and its parameters, such as the anchors of \textit{Drop Local} and the viewpoint of \textit{Drop Occlusion}, are assumed to be known.}

\rev{\noindent \textbf{Evaluation Metrics.} All methods output $2{,}048$ points, which are compared with $2{,}048$ ground-truth points. CD is the mean squared nearest-neighbor distance, summed over both directions. EMD is the cost of an approximate matching computed on squared distances. F-Score is the harmonic mean of precision and recall at a distance threshold of $0.01$. CD and EMD are reported in units of $\times10^{-3}$ and $\times10^{-2}$.}

\begin{table}[t]
    \centering
    \small
    \begin{tabular}{l ccc}
        \toprule
        \textbf{Schedule} & CD $\downarrow$ & EMD $\downarrow$ & F-Score $\uparrow$ \\
        \midrule
        Decreasing ($0.4\!\rightarrow\!0$) & 15.77 & 4.164 & 0.0694 \\
        Constant ($0.2$)                   & 1.358 & 0.680 & 0.3141 \\
        Increasing ($0\!\rightarrow\!0.4$, ours) & \textbf{0.541} & \textbf{0.424} & \textbf{0.3409} \\
        \bottomrule
    \end{tabular}
    \caption{\textbf{Ablation of the step size schedule} on the Chair category, averaged over the four measurement operators. All three schedules share the same trajectory mean ($\bar{\zeta}=0.2$), so the comparison isolates the shape of the schedule rather than its magnitude. \textbf{Bold} indicates the best. (CD: $\times10^{-3}$, EMD: $\times10^{-2}$, F-Score @ $0.01$)}
    \label{tab:step_size_schedule}
\end{table}

\begin{table}[t]
    \centering
    \resizebox{1.0\columnwidth}{!}{
    \begin{tabular}{l@{\hspace{6pt}}c c c c}
        \toprule
        \textbf{Class}
        & \multicolumn{1}{c}{\textbf{\textit{Drop Global}}} 
        & \multicolumn{1}{c}{\textbf{\textit{Drop Local}}}
        & \multicolumn{1}{c}{\textbf{\textit{Drop Occlusion}}} 
        & \multicolumn{1}{c}{\textbf{\textit{Jitter}}} \\
        \midrule
        Chair & 0.4 & 0.4 & 0.4 & 0.4 \\
        Plane & 0.8 & 0.8 & 0.8 & 0.4 \\
        Car   & 0.4 & 0.4 & 0.4 & 0.2 \\
        \bottomrule
    \end{tabular}}
    \caption
    {
        \textbf{Terminal guidance scale $\zeta_{\max}$} used for each category and measurement operator. The step size increases linearly from $\zeta_T=0$ at the initial reverse step to $\zeta_{\max}$ at the final reverse step.
    }
    \label{tab:step_size_hyperparams}
\end{table}

\subsection{Scheduling of Step Size $\mathbf{\zeta}_\mathbf{t}$}
As outlined in Algorithm 1 of the main paper (Line 11), the intermediate state $\mathbf{x}_t$ is updated using a time-dependent step size $\zeta_t$.
Crucially, rather than applying the raw measurement gradient $\nabla_{\mathbf{x}_t} \mathcal{E}$ directly, we normalize it by its $L_2$ norm with a small damping factor, i.e., $\nabla_{\mathbf{x}_t} \mathcal{E} / (\|\nabla_{\mathbf{x}_t} \mathcal{E}\|_2 + \eta)$, where $\eta$ is introduced for numerical stability.
Specifically, during the early stages of the reverse process when noise levels are high, the discrepancy between the highly noisy prediction and the target measurement produces excessively large gradient norms, as shown in~\cref{fig:gradient_norm}.
If applied directly, these massive gradients would easily overwhelm the prior score and push the intermediate state off the valid data manifold.
By normalizing the gradient direction, we decouple the gradient scale from the measurement likelihood, ensuring stable guidance throughout the reverse sampling process. \rev{This normalization is a stabilizing heuristic rather than the exact likelihood score in Eq.~(9) of the main paper. PointDPS should therefore be understood as likelihood-guided reconstruction rather than exact posterior sampling.}

We use a linearly increasing step-size schedule, \begin{equation} \zeta_t = \zeta_{\max}\frac{T-t}{T-1}, \qquad t\in\{T,\ldots,1\}, \end{equation} assigning weak guidance at early reverse steps when $\hat{\mathbf{x}}_0(t)$ is unreliable and stronger guidance later as the estimate becomes more accurate. To isolate the effect of the schedule shape, we compare increasing, constant, and decreasing schedules with the same trajectory mean $\bar{\zeta}=0.2$. As shown in \cref{tab:step_size_schedule}, the increasing schedule performs best, while the decreasing schedule performs worst because it applies its strongest guidance when the denoised estimate is least reliable and provides insufficient guidance at later steps when measurement consistency can be imposed more effectively.

Table~\ref{tab:step_size_hyperparams} reports the terminal guidance scale $\zeta_{\max}$ used for each category and measurement operator. We select $\zeta_{\max}$ separately for each category-operator configuration via grid search over a predefined set of values ranging from $0.05$ to $2.0$, based on validation-set performance.

\subsection{Details of Measurement Discrepancies}
\label{sec:likelihood_sup}
To clarify the design space surrounding the Energy Distance used in PointDPS, we consider three alternative set-based measurement discrepancies: \textbf{Sinkhorn Divergence}, \textbf{Cauchy-Schwarz Divergence}, and \textbf{Chamfer Distance}. Below, we describe the formulation and implementation details of each discrepancy within our framework.

\noindent \textbf{Sinkhorn Divergence}
is a robust, differentiable metric based on entropic regularized optimal transport (OT). Similar to the Energy Distance, the debiased Sinkhorn Divergence $S_\varepsilon(\mathbf{X}, \mathbf{Y})$ is symmetric and mitigates the bias of standard OT by incorporating self-interaction terms:
\begin{equation}
    S_\varepsilon(\mathbf{X}, \mathbf{Y}) = \text{OT}_\varepsilon(\mathbf{X}, \mathbf{Y}) - \frac{1}{2}\text{OT}_\varepsilon(\mathbf{X}, \mathbf{X}) - \frac{1}{2}\text{OT}_\varepsilon(\mathbf{Y}, \mathbf{Y}),
\end{equation}
where $\text{OT}_\varepsilon$ denotes the entropic optimal transport cost with a regularization parameter $\varepsilon > 0$.

\noindent \textbf{Cauchy-Schwarz Divergence.}
Similarly, the empirical CS Divergence measures similarity in the probability density space using a logarithmic combination of information potentials. Let $k(\mathbf{x}, \mathbf{y}) = \exp(-\|\mathbf{x}-\mathbf{y}\|_2^2 / 2\sigma_k^2)$ be the Gaussian kernel.
The empirical information potential between two point sets $\mathbf{U}$ and $\mathbf{V}$ is defined as:
\begin{equation}
    V(\mathbf{U}, \mathbf{V}) = \frac{1}{|\mathbf{U}||\mathbf{V}|} \sum_{\mathbf{u} \in \mathbf{U}, \mathbf{v} \in \mathbf{V}} k(\mathbf{u}, \mathbf{v}).
\end{equation}

Using this notation, the CS Divergence is formulated as:
\begin{multline}
    \mathcal{D}_{CS}(\mathbf{X}, \mathbf{Y}) = -\log V(\mathbf{X}, \mathbf{Y}) \\
    + \tfrac{1}{2} \log V(\mathbf{X}, \mathbf{X}) + \tfrac{1}{2} \log V(\mathbf{Y}, \mathbf{Y}).
\end{multline}

\noindent \textbf{The Chamfer Distance}
is the most direct baseline, as it matches each point to its nearest neighbor in the other set and is thus defined for unordered sets of differing size:
\begin{multline}
    \mathcal{L}_{CD}(\mathbf{X},\mathbf{Y})
    =
    \frac{1}{|\mathbf{X}|}
    \sum_{\mathbf{x}\in\mathbf{X}}
    \min_{\mathbf{y}\in\mathbf{Y}}
    \|\mathbf{x}-\mathbf{y}\|_2^2 \\
    +
    \frac{1}{|\mathbf{Y}|}
    \sum_{\mathbf{y}\in\mathbf{Y}}
    \min_{\mathbf{x}\in\mathbf{X}}
    \|\mathbf{y}-\mathbf{x}\|_2^2.
\end{multline}
Unlike the other three discrepancies, however, this matching is many-to-one: several points of $\mathbf{X}$ may share the same nearest neighbor in $\mathbf{Y}$ at no additional cost.
The Chamfer Distance is therefore insensitive to how mass is distributed over the shape, and guidance driven by it is free to let points accumulate in already well-explained regions.

\begin{figure}[t]
    \centering
    \includegraphics[width=\columnwidth]{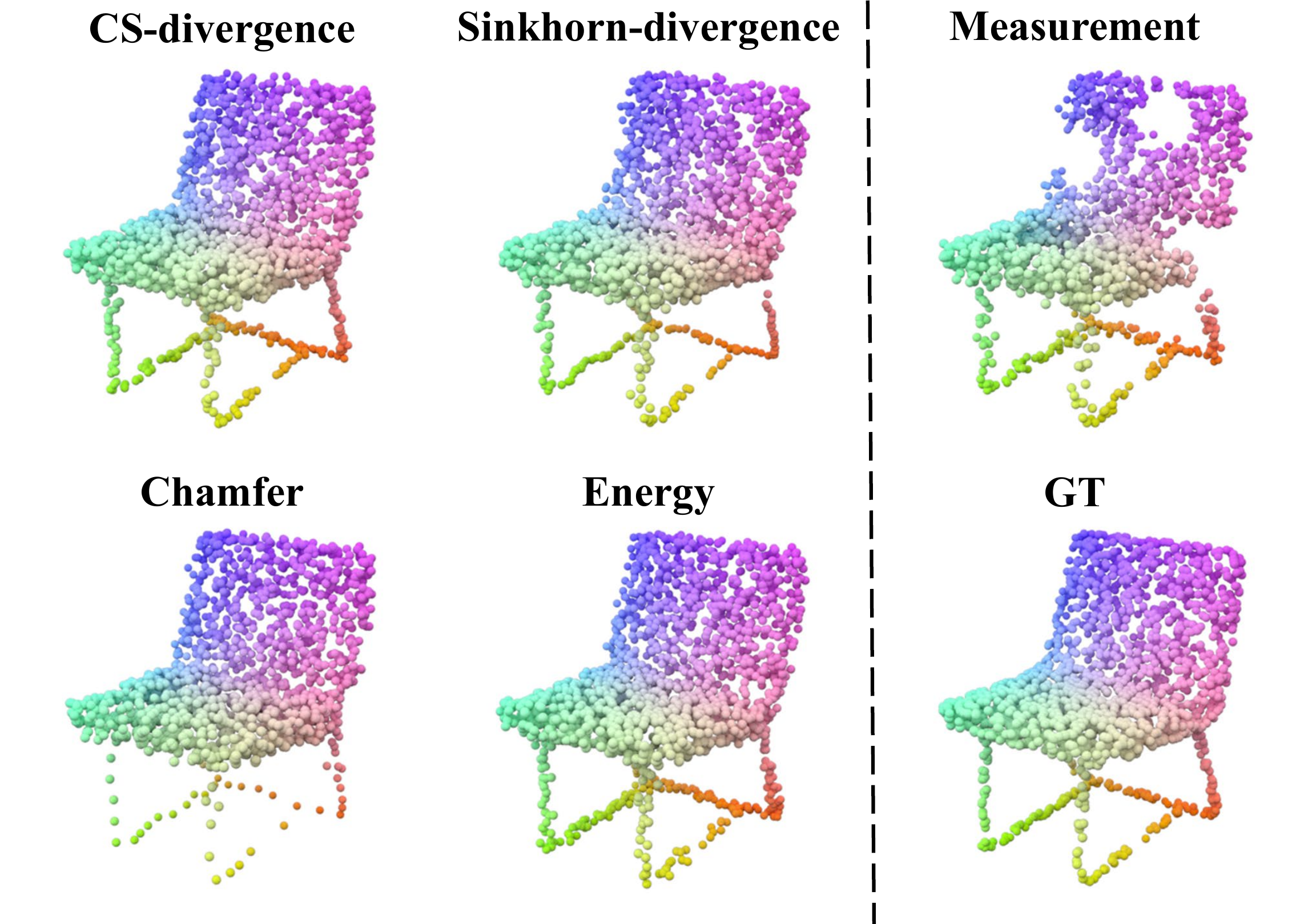}
    \caption{\rev{Effect of measurement discrepancy on \textit{Drop Local}.}}
    \label{fig:ablation_likelihood_sup}
\end{figure}

\noindent \textbf{Experimental Settings and Results.}
To ensure a fair comparison, we strictly maintained identical step size ($\zeta_t$) schedules and architectural configurations across all experiments.
We empirically set the optimal hyperparameters for the baselines: an entropic regularization of $\varepsilon = 0.05$ with $3$ Sinkhorn-Knopp iterations \rev{and the squared Euclidean cost} for the Sinkhorn Divergence, and a linear annealing schedule for the CS Divergence kernel bandwidth $\sigma_k$ (decreasing from $2.0$ at $t=T$ to $0.2$ at $t=0$). \rev{As $\varepsilon\to\infty$, the Sinkhorn Divergence approaches the Energy Distance for the Euclidean cost, whereas for the squared Euclidean cost it only compares the means of the two sets. \cref{fig:ablation_likelihood_sup} shows that the Energy Distance reconstructs coherent chair legs with more uniform point density, whereas the Chamfer Distance produces sparse coverage.}

\begin{table}[t]
    \centering

    \resizebox{\columnwidth}{!}{
    \begin{tabular}{llccc}
        \toprule
        \textbf{Discrepancy} & \textbf{Routing}
        & CD $\downarrow$ & EMD $\downarrow$ & F-Score $\uparrow$ \\
        \midrule
        \multicolumn{5}{l}{\textit{\textbf{Drop Local}}} \\
        \multirow{3}{*}{Energy Distance}
        & Fixed ($t{=}T$) & 0.546 & 1.766 & 0.3818 \\
        & Fixed (mid)     & 0.520 & 1.384 & 0.3845 \\
        & Dynamic (Ours)  & \textbf{0.395} & \textbf{0.140} & \textbf{0.3969} \\
        \cmidrule(lr){1-5}
        \multirow{3}{*}{Sinkhorn Divergence}
        & Fixed ($t{=}T$) & 0.682 & 2.275 & 0.3651 \\
        & Fixed (mid)     & 0.524 & 1.430 & 0.3747 \\
        & Dynamic (Ours)  & \textbf{0.377} & \textbf{0.520} & \textbf{0.3877} \\
        \midrule
        \multicolumn{5}{l}{\textit{\textbf{Drop Occlusion}}} \\
        \multirow{3}{*}{Energy Distance}
        & Fixed ($t{=}T$) & 1.826 & 3.880 & 0.3625 \\
        & Fixed (mid)     & 1.416 & 2.894 & 0.3634 \\
        & Dynamic (Ours)  & \textbf{0.754} & \textbf{0.595}
                          & \textbf{0.3678} \\
        \cmidrule(lr){1-5}
        \multirow{3}{*}{Sinkhorn Divergence}
        & Fixed ($t{=}T$) & 1.938 & 3.721 & 0.3572 \\
        & Fixed (mid)     & 1.377 & 2.794 & \textbf{0.3606} \\
        & Dynamic (Ours)  & \textbf{0.790} & \textbf{0.955} & 0.3580 \\
        \bottomrule
    \end{tabular}}
    \caption{
        \textbf{Ablation of routing strategy.} Results are reported on Chair using $\zeta_{\max}=0.4$, with the same test set. Within each block, the routing indices are either fixed at the initial reverse step, fixed after the midpoint, or recomputed at every reverse step. \textbf{Bold} indicates the best result.
    }
    \label{tab:routing_sup}
\end{table}

\begin{figure*}[!t]
    \centering
    \includegraphics[width=.99\linewidth]{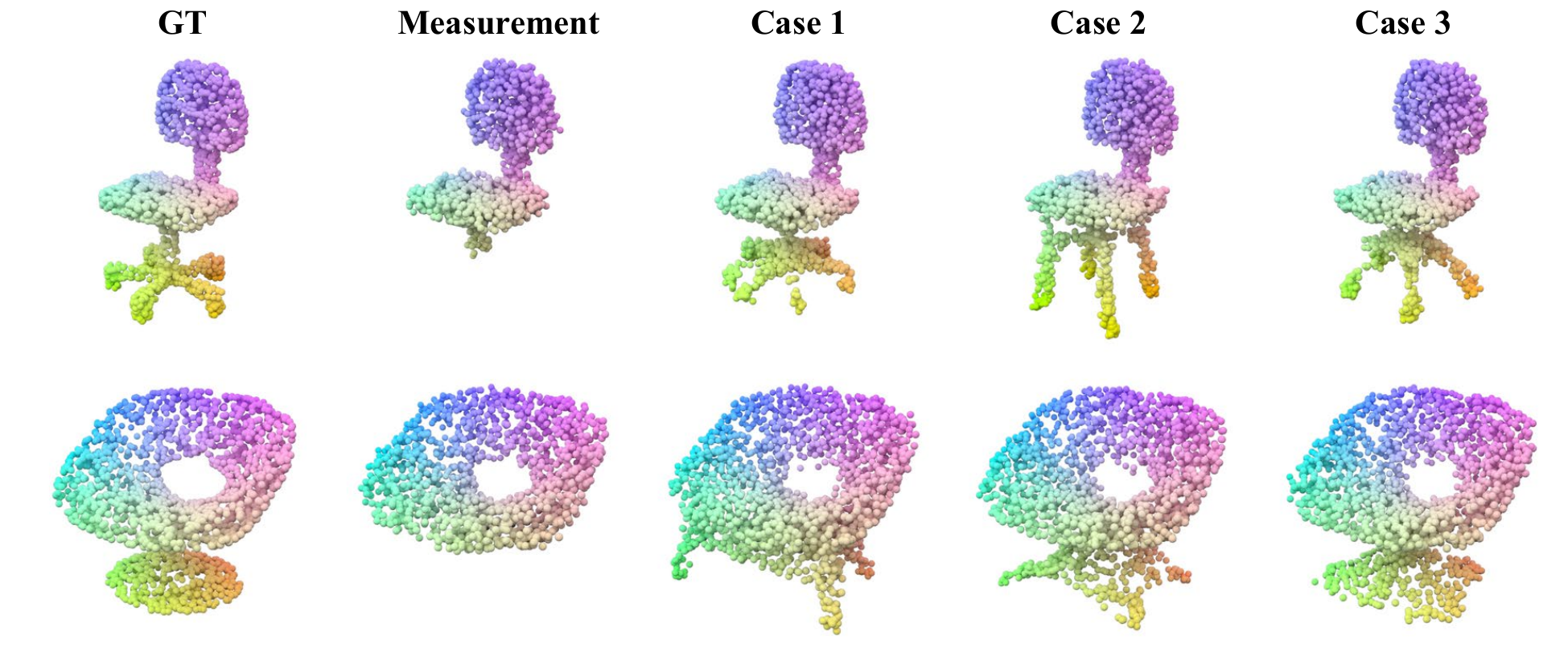}
    \caption{
        \textbf{Diversity under the same measurement.} Three independent PointDPS reconstructions obtained from the \textit{Drop Occlusion} measurement. The observed geometry is preserved across samples, while the unobserved regions exhibit diverse yet plausible completions.
    }
    \label{fig:diversity}
\end{figure*}

\begin{figure}[!t]
    \centering
    \captionsetup{type=figure}
    \includegraphics[width=.99\linewidth]{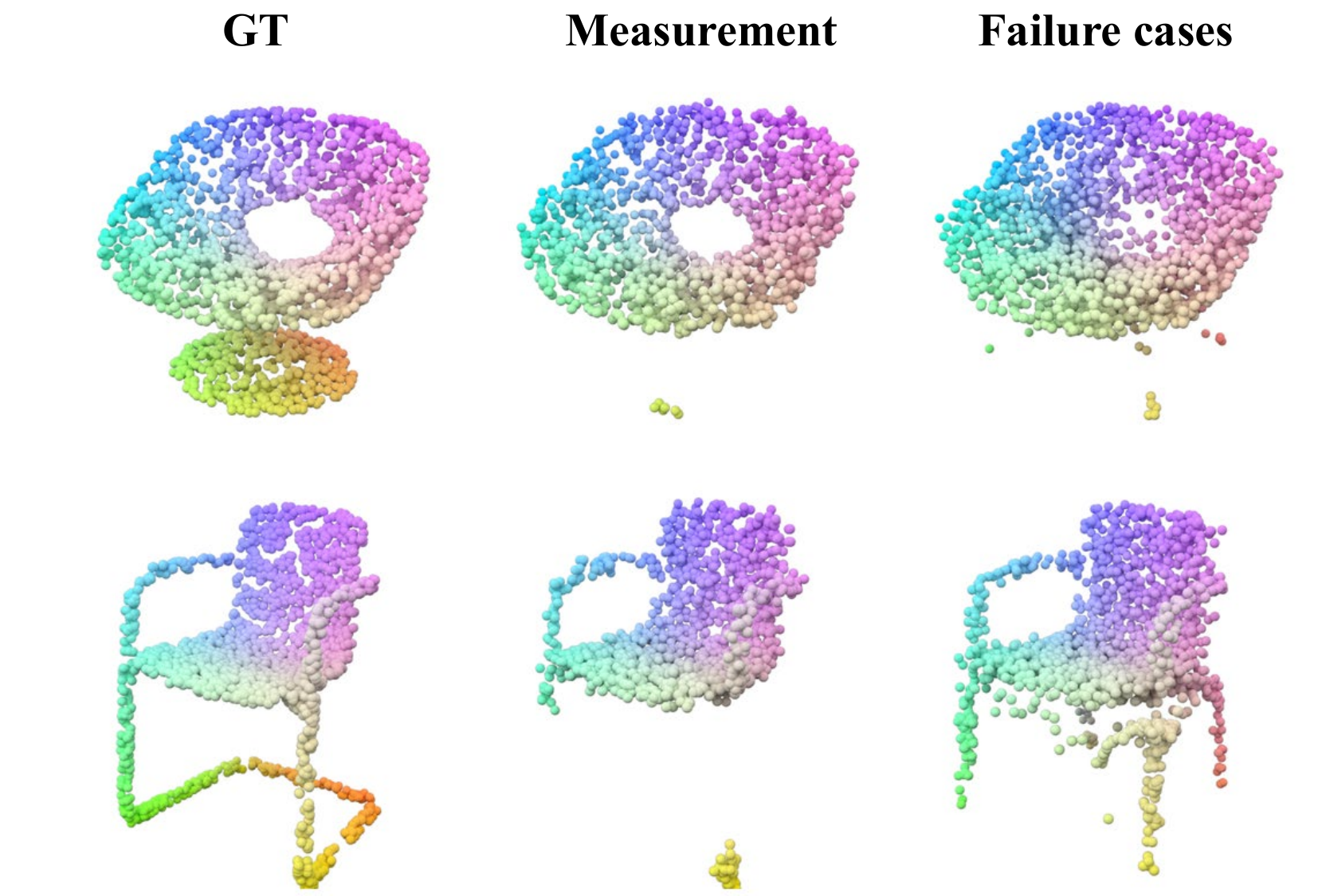}
    \caption{\textbf{Failure cases} on the chair under \textit{Drop Occlusion}.}
    \label{fig:failure_cases}
\end{figure}

\section{Ablation of routing strategy.}
\label{sec:routing_sup}

Both \textit{Drop Local} and \textit{Drop Occlusion} determine the selected points from the current geometry. \textit{Drop Local} removes points near fixed cluster anchors, whereas \textit{Drop Occlusion} retains points closest to a fixed viewpoint. Although these sensing parameters remain unchanged, the corresponding routing indices vary as the estimated geometry evolves. PointDPS therefore recomputes the indices at every reverse step and holds them fixed only during the associated backward pass. We compare this dynamic routing with two stale-routing variants: one that fixes the indices at $t=T$, and a stronger variant that updates them during the first half of sampling and fixes them at the midpoint. We repeat the comparison using both Energy Distance and Sinkhorn Divergence to separate the effect of routing refresh from that of the measurement discrepancy.

As shown in \cref{tab:routing_sup}, dynamic routing achieves the best CD and EMD for both operators under both discrepancies, while performance degrades more severely when the routing is fixed earlier. Once the geometry changes, fixed routing continues to guide an outdated subset of points and no longer represents the intended forward operator at the current estimate. The consistent trend across Energy Distance and Sinkhorn Divergence indicates that the degradation arises from stale routing rather than from a particular discrepancy function. This stale assignment can also produce uneven point coverage between the observed and unobserved regions, which is reflected more strongly in EMD than in the threshold-based F-Score.

\rev{Removing the operator altogether, i.e., comparing the full estimate $\hat{\mathbf{x}}_0$ with $\mathbf{y}$, degrades CD/EMD/F-Score on Chair \textit{Drop Occlusion} to 2.825/3.938/0.3903 from 0.755/0.595/0.3674. The points crowd into the observed region, which slightly raises the F-Score but leaves the occluded part uncovered.}

\section{Runtime Analysis}
\label{sec:runtime_sup}
To characterize the computational cost of operator-flexible zero-shot
inference, we compare PointDPS with CSGM. Runtime is measured on a single H200 GPU with a batch size of $32$ and reported per sample after one warm-up batch. PointDPS requires $1.48$~s per sample, which is comparable to the $1.47$~s required by CSGM. Within PointDPS, the forward and backward passes through the diffusion prior account for $0.60$~s and $0.75$~s, respectively, whereas the forward operator and measurement discrepancy together require only $0.08$~s. The remaining runtime is attributable to reverse-sampling updates and other implementation overhead. \rev{In a second measurement on Chair \textit{Drop Local} with TF32 matrix multiplication on the same GPU, PointDPS, NSDS, CSGM, and SDEdit take $1.36$, $1.36$, $1.38$, and $0.23$~s per sample, respectively.}

\begin{table*}[t]
\centering
\setlength{\tabcolsep}{2.8pt}

\resizebox{\textwidth}{!}{%
    \small
    \begin{tabular}{ccc ccc ccc ccc ccc}
        \toprule
        \multirow{2}{*}{\textbf{Class}}
        & \multirow{2}{*}{\textbf{Setting}}
        & \multirow{2}{*}{\textbf{Method}}
        & \multicolumn{3}{c}{\textit{\textbf{Drop Global}}}
        & \multicolumn{3}{c}{\textit{\textbf{Drop Local}}}
        & \multicolumn{3}{c}{\textit{\textbf{Drop Occlusion}}}
        & \multicolumn{3}{c}{\textit{\textbf{Jitter}}} \\
        \cmidrule(lr){4-6}
        \cmidrule(lr){7-9}
        \cmidrule(lr){10-12}
        \cmidrule(lr){13-15}

        & & & CD $\downarrow$ & EMD $\downarrow$ & F-Score $\uparrow$
        & CD $\downarrow$ & EMD $\downarrow$ & F-Score $\uparrow$
        & CD $\downarrow$ & EMD $\downarrow$ & F-Score $\uparrow$
        & CD $\downarrow$ & EMD $\downarrow$ & F-Score $\uparrow$ \\
        \midrule

        \rowcolor{gray!20}\cellcolor{white}\multirow{7}{*}{Lamp}
        & Supervised
        & SVDFormer / PD-LTS
        & 0.195 & 1.595 & 0.6973
        & 0.274 & 2.049 & 0.6760
        & 0.473 & 3.928 & 0.6370
        & 0.227 & 0.840 & 0.6380 \\

        \cmidrule(lr){2-15}

        & \multirow{6}{*}{Zero-shot}
        & ADMM-TV
        & 1.844 & 5.239 & \underline{0.4257}
        & 1.269 & 2.285 & \underline{0.4966}
        & 109.500 & 13.800 & \underline{0.4356}
        & \textbf{0.451} & 0.186 & \textbf{0.3706} \\

        &
        & PnP-ADMM
        & 1.174 & 5.300 & 0.3652
        & \underline{0.814} & \underline{2.143} & 0.4650
        & \underline{4.369} & \underline{3.290} & 0.4315
        & \underline{0.583} & \textbf{0.107} & 0.3206 \\

        &
        & CSGM
        & 1.483 & 7.825 & 0.2450
        & 1.922 & 7.042 & 0.2240
        & 6.214 & 6.215 & 0.2221
        & 1.575 & 7.898 & 0.2138 \\

        &
        & SDEdit
        & 11.750 & 3.499 & 0.0860
        & 11.820 & 3.715 & 0.0820
        & 15.980 & 6.442 & 0.0700
        & 3.157 & 1.154 & 0.1720 \\

        &
        & DDRM
        & \textbf{0.541} & \underline{1.035} & 0.3810
        & - & - & -
        & - & - & -
        & 0.740 & 0.175 & 0.2640 \\

        &
        & Ours
        & \underline{0.545} & \textbf{0.957} & \textbf{0.4630}
        & \textbf{0.359} & \textbf{0.122} & \textbf{0.5358}
        & \textbf{1.775} & \textbf{0.792} & \textbf{0.4814}
        & 0.766 & \underline{0.155} & \underline{0.3225} \\

        \midrule

        \rowcolor{gray!20}\cellcolor{white}\multirow{7}{*}{Sofa}
        & Supervised
        & SVDFormer / PD-LTS
        & 0.368 & 0.744 & 0.4259
        & 0.378 & 1.247 & 0.4260
        & 0.469 & 3.128 & 0.3974
        & 0.429 & 0.311 & 0.3155 \\

        \cmidrule(lr){2-15}

        & \multirow{6}{*}{Zero-shot}
        & ADMM-TV
        & 0.894 & 4.814 & \underline{0.2305}
        & 1.562 & 1.954 & \textbf{0.3038}
        & 4.746 & 2.604 & \underline{0.2669}
        & 0.840 & 0.336 & 0.1553 \\

        &
        & PnP-ADMM
        & 0.816 & 4.896 & 0.2216
        & 1.127 & \underline{1.941} & 0.2949
        & 3.692 & 3.055 & 0.2664
        & \underline{0.746} & \underline{0.134} & \underline{0.1728} \\

        &
        & CSGM
        & 0.990 & 2.617 & 0.1553
        & \underline{1.000} & 2.539 & 0.1552
        & \underline{1.724} & \underline{2.422} & 0.1545
        & 1.032 & 2.586 & 0.1370 \\

        &
        & SDEdit
        & 4.058 & 2.268 & 0.0700
        & 4.551 & 2.925 & 0.0700
        & 7.477 & 6.586 & 0.0620
        & 1.841 & 0.965 & 0.0950 \\

        &
        & DDRM
        & \underline{0.647} & \underline{1.016} & 0.2260
        & - & - & -
        & - & - & -
        & 0.858 & 0.189 & 0.1430 \\

        &
        & Ours
        & \textbf{0.593} & \textbf{0.903} & \textbf{0.2528}
        & \textbf{0.486} & \textbf{0.149} & \underline{0.3002}
        & \textbf{0.719} & \textbf{0.454} & \textbf{0.2771}
        & \textbf{0.638} & \textbf{0.130} & \textbf{0.1905} \\

        \bottomrule
    \end{tabular}%
}
\caption{
    Quantitative comparison with baselines on two additional ShapeNet
    categories: Lamp and Sofa. Bold and underlined values
    indicate the best and second-best results among the zero-shot methods.
    Supervised references (shaded), namely SVDFormer for Drop Global,
    Drop Local, and Drop Occlusion and PD-LTS for Jitter, are shown only
    as an upper reference, not as directly comparable baselines.
}
\label{tab:main_table_supp}

\end{table*}

\section{Diversity \& Failure Cases}
\label{sec:diversity_failure_sup}

Unlike a deterministic supervised regressor, PointDPS can generate multiple reconstructions from the same measurement by repeating the stochastic reverse-sampling process. As shown in \cref{fig:diversity}, the generated samples preserve the observed geometry while varying in the occluded regions. This behavior reflects uncertainty in parts of the shape that are not constrained by the measurement.

We also report representative failure cases in \cref{fig:failure_cases}. When severe occlusion removes most of the observations associated with thin or disconnected components, the measurement provides insufficient evidence to determine their geometry. In such cases, PointDPS recovers the dominant structure but may omit or distort weakly observed parts, such as the base or legs.

\section{Additional Quantitative $\&$ Qualitative Results}
\label{sec:qual_sup}
\begin{figure*}[p]
    \centering
    \includegraphics[width=.99\linewidth]{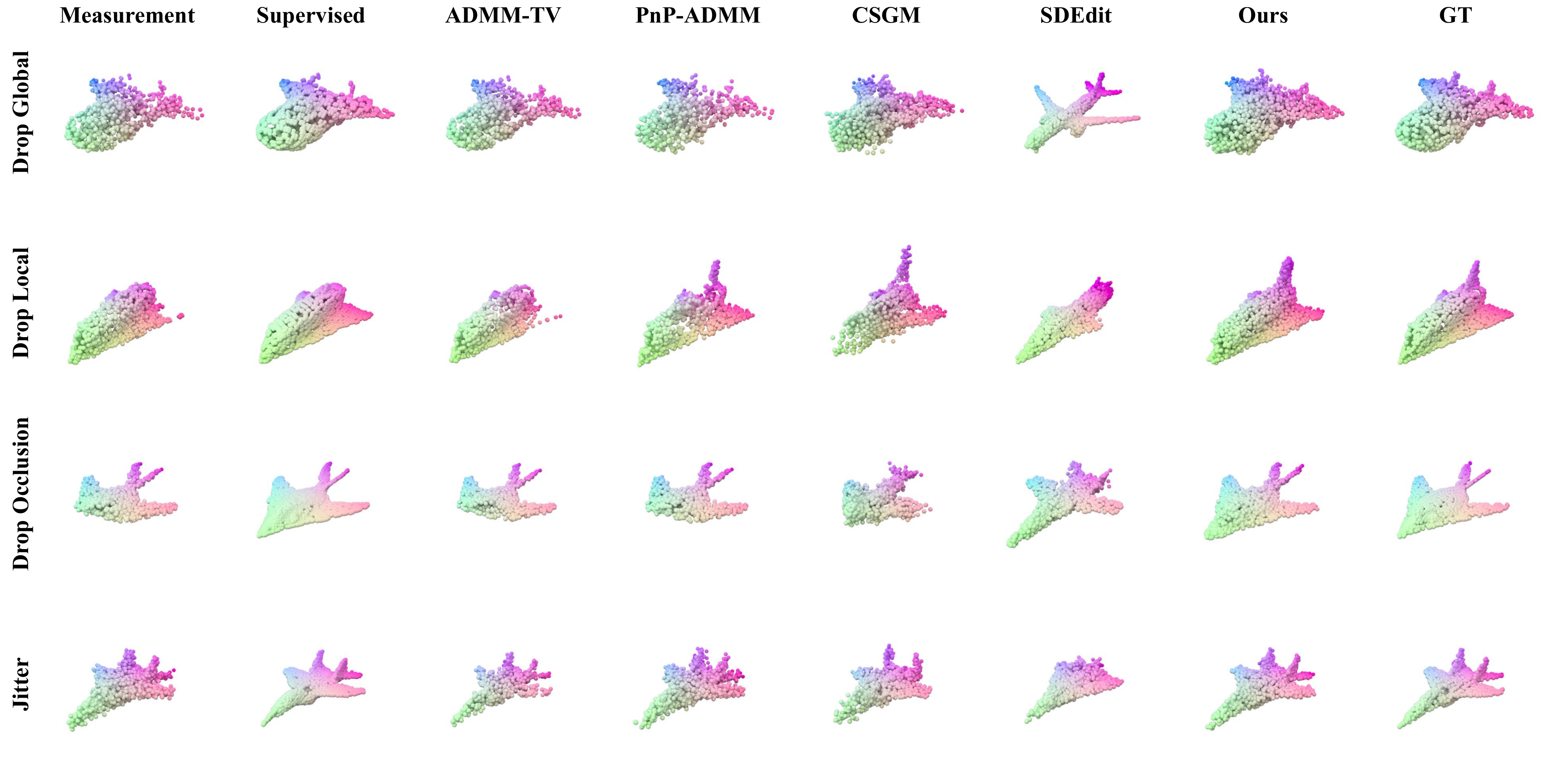}
    \caption{Additional qualitative results for the Plane category on the ShapeNet dataset.}
    \label{fig:qual_plane}
\end{figure*}

\begin{figure*}[h]
    \centering
    \includegraphics[width=.99\linewidth]{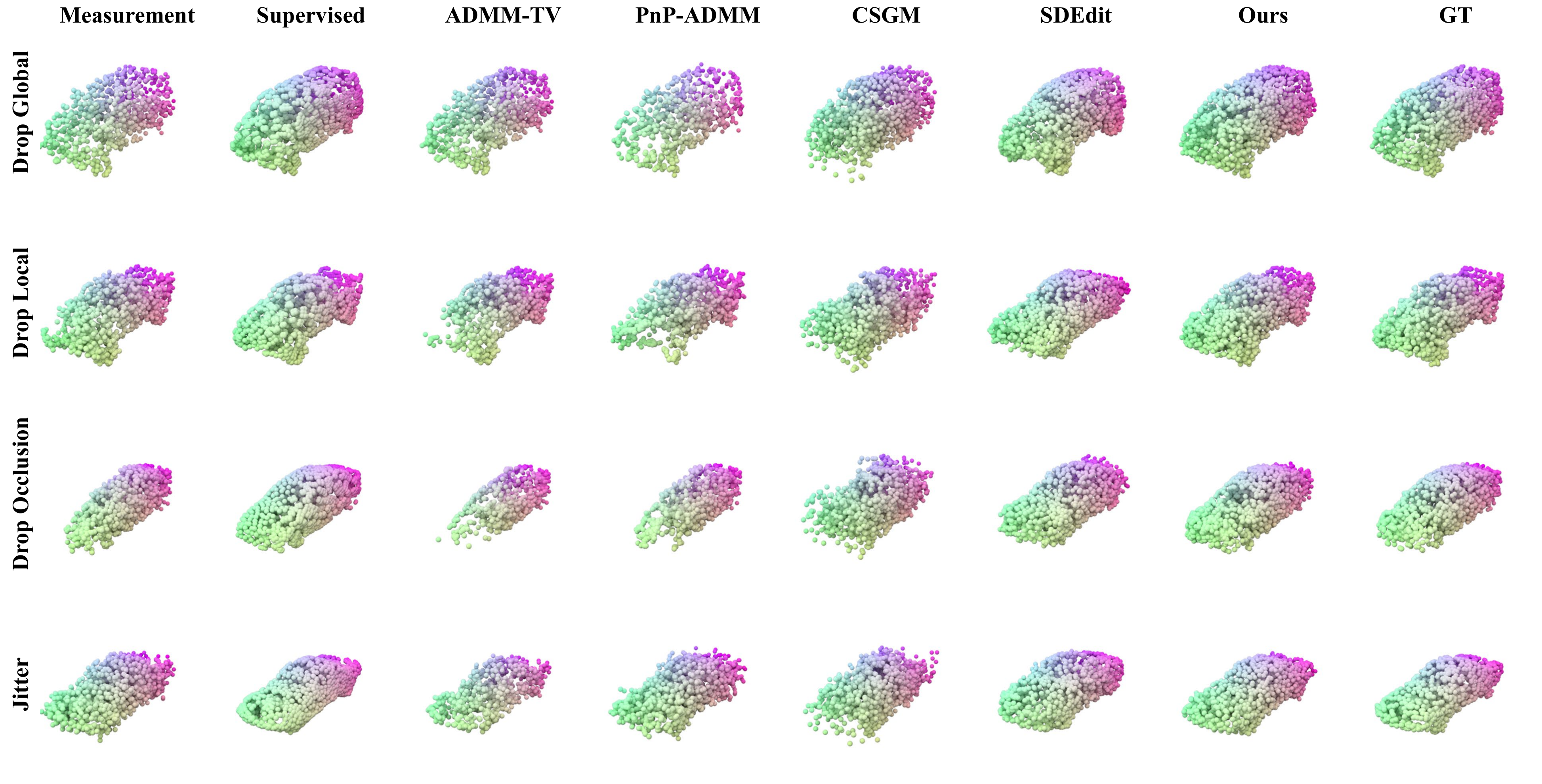}
    \caption{Additional qualitative results for the Car category on the ShapeNet dataset.}
    \label{fig:qual_car}
\end{figure*}

\begin{figure*}[h]
    \centering
    \includegraphics[width=.99\textwidth]{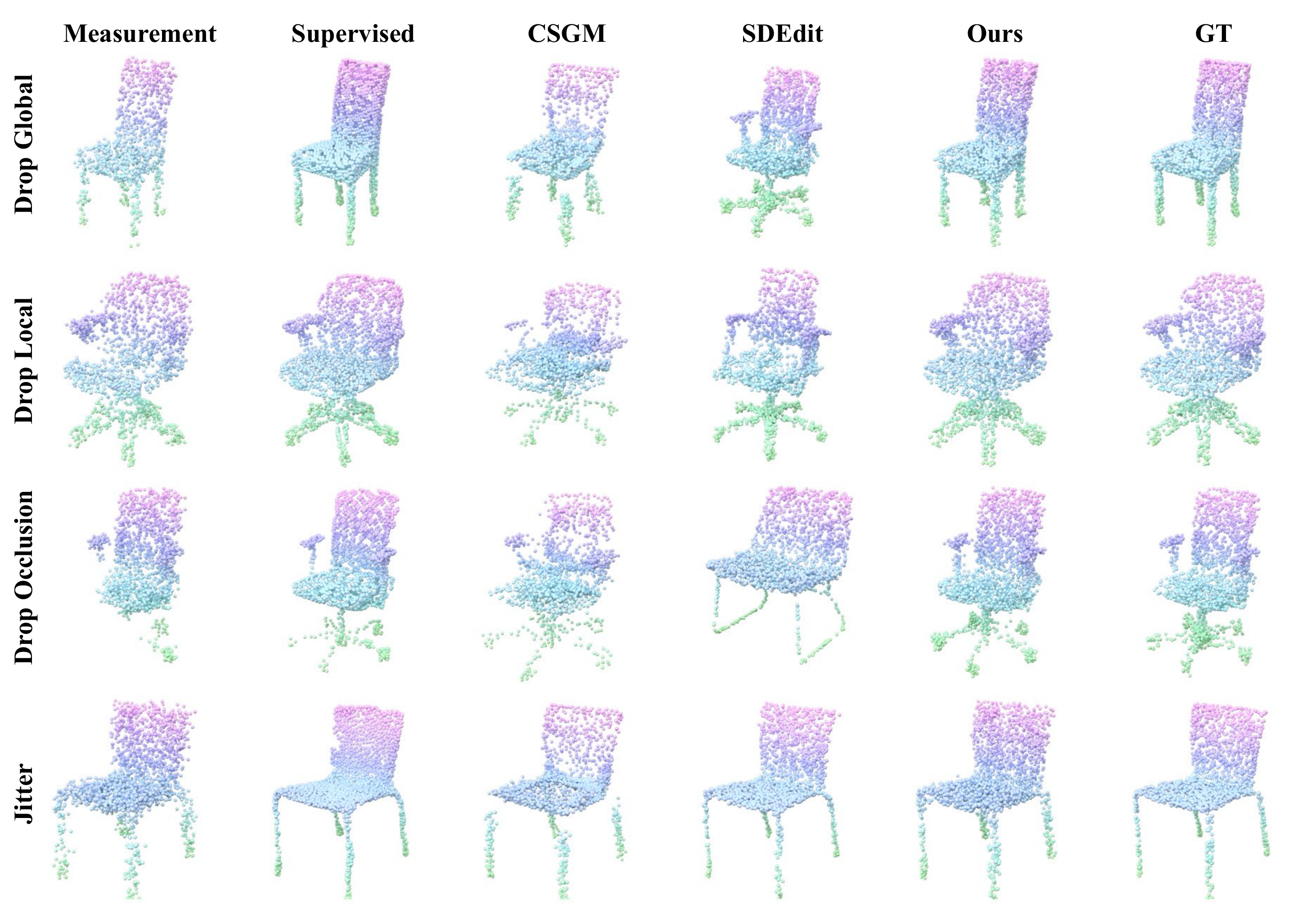}
    \caption{Additional qualitative results for the Chair category on the real-scene USSPA dataset.}
    \label{fig:qual_chair_usspa}
\end{figure*}

We provide additional quantitative and qualitative results to further evaluate the generality of PointDPS. First, we report quantitative comparisons with the baselines on two additional ShapeNet~\cite{chang2015shapenet} categories, Lamp and Sofa, as shown in \cref{tab:main_table_supp}. We also extend the qualitative evaluation beyond the Chair category to Plane and Car from ShapeNet under the four measurement operators: \textit{Drop Global}, \textit{Drop Local}, \textit{Drop Occlusion}, and \textit{Jitter}, as shown in \cref{fig:qual_plane,fig:qual_car}. Finally, we present qualitative reconstructions of chairs from the real-scene USSPA dataset~\cite{ma2023usspa} in \cref{fig:qual_chair_usspa}.

\begin{table}[t]
    \centering

    \begin{tabular}{lccc}
        \toprule
        \textbf{Method}
        & $N{=}2048$
        & $N{=}4096$
        & $N{=}8192$ \\
        \midrule
        SVDFormer & $2.8$~GB  & $9.4$~GB  & $34.7$~GB \\
        CSGM & $2.5$~GB  & $6.3$~GB  & $19.7$~GB \\
        PointDPS  & $6.9$~GB & $11.0$~GB & $27.4$~GB \\
        \bottomrule
    \end{tabular}
    \caption{
        \textbf{Peak-memory scaling with point count} on the Chair category, measured on a single H200 GPU with a batch size of $32$.
    }
    \label{tab:cost_scaling_sup}
\end{table}

\section{Scalability Analysis}

\Cref{tab:cost_scaling_sup} compares peak-memory growth with the number of input points. Both PointDPS and the resolution-scaled SVDFormer contain quadratic memory components, arising from the pairwise Energy Distance and resolution-dependent point processing, respectively. Under the adopted fixed-grid DiT-3D prior, a substantial part of the PointDPS memory is independent of $N$, resulting in milder effective growth over the evaluated range.

\section{\rev{Additional Comparisons and Analyses}}
\label{sec:additional_sup}

\rev{\noindent \textbf{Comparison with NSDS.} NSDS~\cite{cheng2023null} estimates the subsampling from nearest-neighbor correspondences and replaces the range-space content of the estimate with the measurement. As no official code is available, we reimplement it with our DiT-3D prior. It does not use operator parameters such as anchors or viewpoints. As shown in \cref{tab:nsds_sup}, PointDPS is better in all settings and metrics, with average CD/EMD/F-Score of 0.445/0.355/0.4365 compared with 2.995/4.067/0.3080 for NSDS.}

\begin{table*}[t]
    \revcolor
    \centering
    \small
    \setlength{\tabcolsep}{3pt}
    \begin{tabular}{cc ccc ccc ccc ccc}
        \toprule
        \multirow{2}{*}{\textbf{Class}} & \multirow{2}{*}{\textbf{Method}}
        & \multicolumn{3}{c}{\textit{\textbf{Drop Global}}}
        & \multicolumn{3}{c}{\textit{\textbf{Drop Local}}}
        & \multicolumn{3}{c}{\textit{\textbf{Drop Occlusion}}}
        & \multicolumn{3}{c}{\textit{\textbf{Jitter}}} \\
        \cmidrule(lr){3-5}\cmidrule(lr){6-8}\cmidrule(lr){9-11}\cmidrule(lr){12-14}
        & & CD $\downarrow$ & EMD $\downarrow$ & F-Score $\uparrow$
        & CD $\downarrow$ & EMD $\downarrow$ & F-Score $\uparrow$
        & CD $\downarrow$ & EMD $\downarrow$ & F-Score $\uparrow$
        & CD $\downarrow$ & EMD $\downarrow$ & F-Score $\uparrow$ \\
        \midrule
        \multirow{2}{*}{Chair} & NSDS & 4.738 & 5.757 & 0.2247 & 4.676 & 5.692 & 0.2432 & 5.767 & 6.027 & 0.2279 & 4.093 & 5.351 & 0.1438 \\
        & Ours & 0.516 & 0.846 & 0.3417 & 0.397 & 0.140 & 0.3967 & 0.755 & 0.595 & 0.3674 & 0.507 & 0.111 & 0.2564 \\
        \midrule
        \multirow{2}{*}{Plane} & NSDS & 2.392 & 3.841 & 0.4867 & 2.423 & 3.823 & 0.5056 & 3.080 & 4.088 & 0.4777 & 2.163 & 3.591 & 0.3930 \\
        & Ours & 0.248 & 0.514 & 0.6523 & 0.193 & 0.072 & 0.7146 & 0.491 & 0.547 & 0.6576 & 0.236 & 0.059 & 0.6092 \\
        \midrule
        \multirow{2}{*}{Car} & NSDS & 1.625 & 2.642 & 0.2633 & 1.569 & 2.572 & 0.2884 & 1.799 & 2.952 & 0.2722 & 1.616 & 2.471 & 0.1696 \\
        & Ours & 0.513 & 0.822 & 0.3014 & 0.433 & 0.126 & 0.3517 & 0.533 & 0.324 & 0.3309 & 0.519 & 0.107 & 0.2577 \\
        \bottomrule
    \end{tabular}
    \caption{\textbf{Comparison with NSDS} on the settings of Table~1 in the main paper.}
    \label{tab:nsds_sup}
\end{table*}

\rev{\noindent \textbf{Comparison with ComPC and GenPC.} We run the released code of ComPC~\cite{huang2025compc} and GenPC~\cite{li2025genpc} on the Chair test set under \textit{Drop Occlusion}, which matches their single-view setting. Both estimate the camera from the partial scan, and we replace this estimate with the true viewpoint. As both expect dense scans, their input is obtained by applying the same operator, viewpoint, and noise level to the $15{,}000$-point cloud of each shape, which keeps $11{,}250$ points. Their outputs are reduced to $2{,}048$ points by farthest point sampling and evaluated against the same ground truth as Table~1 of the main paper. PointDPS is better than both methods on at least 97\% of the shapes in every metric.}

\rev{\noindent \textbf{Joint and Unseen-Category Priors.} We train a single DiT-3D prior on Chair, Plane, and Car together and use it with the same guidance scales as the category-specific priors. As shown in \cref{tab:joint_sup}, it performs on par with the category-specific priors. On Sofa and Lamp, which are unseen by the joint prior, it is used without a class label and falls behind the priors trained on each category, more so for Lamp.}

\begin{table*}[t]
    \revcolor
    \centering
    \small
    \setlength{\tabcolsep}{3pt}
    \begin{tabular}{cc ccc ccc ccc ccc}
        \toprule
        \multirow{2}{*}{\textbf{Class}} & \multirow{2}{*}{\textbf{Prior}}
        & \multicolumn{3}{c}{\textit{\textbf{Drop Global}}}
        & \multicolumn{3}{c}{\textit{\textbf{Drop Local}}}
        & \multicolumn{3}{c}{\textit{\textbf{Drop Occlusion}}}
        & \multicolumn{3}{c}{\textit{\textbf{Jitter}}} \\
        \cmidrule(lr){3-5}\cmidrule(lr){6-8}\cmidrule(lr){9-11}\cmidrule(lr){12-14}
        & & CD $\downarrow$ & EMD $\downarrow$ & F-Score $\uparrow$
        & CD $\downarrow$ & EMD $\downarrow$ & F-Score $\uparrow$
        & CD $\downarrow$ & EMD $\downarrow$ & F-Score $\uparrow$
        & CD $\downarrow$ & EMD $\downarrow$ & F-Score $\uparrow$ \\
        \midrule
        \multirow{2}{*}{Chair} & Joint & 0.499 & 0.823 & 0.3449 & 0.389 & 0.138 & 0.4019 & 0.738 & 0.607 & 0.3731 & 0.507 & 0.110 & 0.2574 \\
        & Category-specific & 0.516 & 0.846 & 0.3417 & 0.397 & 0.140 & 0.3967 & 0.755 & 0.595 & 0.3674 & 0.507 & 0.111 & 0.2564 \\
        \midrule
        \multirow{2}{*}{Plane} & Joint & 0.255 & 0.525 & 0.6547 & 0.186 & 0.067 & 0.7195 & 0.447 & 0.445 & 0.6655 & 0.234 & 0.056 & 0.6002 \\
        & Category-specific & 0.248 & 0.514 & 0.6523 & 0.193 & 0.072 & 0.7146 & 0.491 & 0.547 & 0.6576 & 0.236 & 0.059 & 0.6092 \\
        \midrule
        \multirow{2}{*}{Car} & Joint & 0.517 & 0.798 & 0.2974 & 0.433 & 0.125 & 0.3490 & 0.540 & 0.320 & 0.3264 & 0.534 & 0.107 & 0.2468 \\
        & Category-specific & 0.513 & 0.822 & 0.3014 & 0.433 & 0.126 & 0.3517 & 0.533 & 0.324 & 0.3309 & 0.519 & 0.107 & 0.2577 \\
        \midrule
        \multirow{2}{*}{Sofa} & Joint & - & - & - & - & - & - & 0.975 & 0.602 & 0.2766 & - & - & - \\
        & Category-specific & - & - & - & - & - & - & 0.719 & 0.454 & 0.2771 & - & - & - \\
        \midrule
        \multirow{2}{*}{Lamp} & Joint & - & - & - & - & - & - & 4.457 & 1.330 & 0.4294 & - & - & - \\
        & Category-specific & - & - & - & - & - & - & 1.775 & 0.792 & 0.4814 & - & - & - \\
        \bottomrule
    \end{tabular}
    \caption{\textbf{Joint versus category-specific priors.} The joint prior is trained on Chair, Plane, and Car, so Sofa and Lamp are unseen.}
    \label{tab:joint_sup}
\end{table*}

\rev{\noindent \textbf{Self-Interaction Weight.} We scale the self-interaction term of the Energy Distance in Eq.~(11) of the main paper by $\lambda$, so that $\lambda=1$ recovers the Energy Distance and $\lambda=0$ keeps only the cross term. As shown in \cref{tab:lambda_sup}, performance peaks sharply at $\lambda=1$, the only weight for which the discrepancy is minimized when the distributions of $\mathbf{X}$ and $\mathbf{Y}$ match. Smaller weights let the points collapse, and larger weights spread them too far.}

\begin{table}[t]
    \revcolor
    \centering
    \small
    \setlength{\tabcolsep}{3pt}
    \begin{tabular}{c ccc ccc}
        \toprule
        \multirow{2}{*}{$\lambda$}
        & \multicolumn{3}{c}{\textit{\textbf{Drop Global}}}
        & \multicolumn{3}{c}{\textit{\textbf{Drop Occlusion}}} \\
        \cmidrule(lr){2-4}\cmidrule(lr){5-7}
        & CD $\downarrow$ & EMD $\downarrow$ & F $\uparrow$
        & CD $\downarrow$ & EMD $\downarrow$ & F $\uparrow$ \\
        \midrule
        $0$ & 26.405 & 6.690 & 0.0294 & 49.632 & 7.555 & 0.0077 \\
        $0.5$ & 17.932 & 4.386 & 0.0881 & 19.574 & 4.818 & 0.0884 \\
        $0.75$ & 5.090 & 2.165 & 0.1622 & 7.114 & 2.847 & 0.1756 \\
        $1$ (ED) & 0.516 & 0.846 & 0.3417 & 0.755 & 0.595 & 0.3674 \\
        $1.25$ & 64.365 & 13.401 & 0.0636 & 61.368 & 13.204 & 0.0742 \\
        $1.5$ & 109.919 & 23.106 & 0.0448 & 93.429 & 20.618 & 0.0408 \\
        \bottomrule
    \end{tabular}
    \caption{\textbf{Weight $\lambda$ of the self-interaction term} on Chair.}
    \label{tab:lambda_sup}
\end{table}

\rev{\noindent \textbf{Gaussian MMD.} The Energy Distance is a maximum mean discrepancy (MMD) with the distance kernel. To separate the effect of the kernel from the MMD form, we replace it with a Gaussian kernel whose bandwidth $\sigma_k$ is either annealed as for the CS Divergence or fixed. As shown in \cref{tab:gmmd_sup}, every Gaussian variant is worse than the Energy Distance on all operators and metrics, and a fixed bandwidth is worse still. The gain therefore comes from the scale-free distance kernel rather than from the MMD form.}

\begin{table*}[t]
    \revcolor
    \centering
    \small
    \setlength{\tabcolsep}{2.8pt}
    \begin{tabular}{l ccc ccc ccc ccc}
        \toprule
        \multirow{2}{*}{\textbf{Discrepancy}}
        & \multicolumn{3}{c}{\textit{\textbf{Drop Global}}}
        & \multicolumn{3}{c}{\textit{\textbf{Drop Local}}}
        & \multicolumn{3}{c}{\textit{\textbf{Drop Occlusion}}}
        & \multicolumn{3}{c}{\textit{\textbf{Jitter}}} \\
        \cmidrule(lr){2-4}\cmidrule(lr){5-7}\cmidrule(lr){8-10}\cmidrule(lr){11-13}
        & CD $\downarrow$ & EMD $\downarrow$ & F-Score $\uparrow$
        & CD $\downarrow$ & EMD $\downarrow$ & F-Score $\uparrow$
        & CD $\downarrow$ & EMD $\downarrow$ & F-Score $\uparrow$
        & CD $\downarrow$ & EMD $\downarrow$ & F-Score $\uparrow$ \\
        \midrule
        Energy Distance & 0.516 & 0.846 & 0.3417 & 0.397 & 0.140 & 0.3967 & 0.755 & 0.595 & 0.3674 & 0.507 & 0.111 & 0.2564 \\
        Gaussian, $\sigma_k$: $2.0\rightarrow0.2$ & 1.562 & 1.633 & 0.3128 & 2.588 & 1.211 & 0.3563 & 1.336 & 1.038 & 0.3392 & 3.726 & 1.559 & 0.2296 \\
        Gaussian, $\sigma_k=0.5$ & 6.478 & 4.452 & 0.2354 & - & - & - & 6.828 & 3.022 & 0.2556 & - & - & - \\
        Gaussian, $\sigma_k=0.1$ & 15.174 & 8.863 & 0.1968 & - & - & - & 14.030 & 8.415 & 0.2812 & - & - & - \\
        \bottomrule
    \end{tabular}
    \caption{\textbf{Energy Distance versus Gaussian MMD} on Chair, with the bandwidth $\sigma_k$ annealed or fixed.}
    \label{tab:gmmd_sup}
\end{table*}

\rev{\noindent \textbf{Drop Local Anchors.} ADMM-TV, PnP-ADMM, and CSGM receive the same anchors as PointDPS, whereas SDEdit, NSDS, and the supervised references do not. To test the sensitivity to anchor accuracy, we perturb each anchor with Gaussian noise of standard deviation $0.05$, $0.1$, and $0.2$ in the normalized coordinate frame, where the median hole radius is $0.55$. On Chair, CD/EMD/F-Score change from 0.397/0.140/0.3967 with exact anchors to 0.395/0.176/0.3960, 0.402/0.229/0.3940, 0.428/0.329/0.3892, respectively, and remain far better than NSDS (4.676/5.692/0.2432).}

\rev{\noindent \textbf{Measurement Consistency.} We compute the mean distance from each observed point to its nearest neighbor in the reconstruction ($\times10^{2}$) and compare it with the same distance to the ground truth, which reflects the measurement noise. On Chair, the two are 1.097 and 1.073 for \textit{Drop Global}, 1.096 and 1.074 for \textit{Drop Local}, and 1.095 and 1.072 for \textit{Drop Occlusion}, within 2.2\%. For \textit{Jitter}, the reconstruction is closer to the measurement than the ground truth (1.365 vs.\ 1.683), indicating slight fitting of the noise.}

\rev{\noindent \textbf{Seed Variance.} All results in the main paper are single runs. With two additional seeds on Chair, CD, EMD, and F-Score change by at most 0.011, 0.035, and 0.001 across the four operators.}

\section{Limitations}
\label{sec:limitations}
PointDPS relies on a pre-trained diffusion model as its generative prior, and its reconstruction quality is therefore ultimately bounded by the quality and coverage of that prior. When the target geometry lies outside the learned distribution, posterior guidance alone may not recover an accurate shape. In addition, PointDPS requires many reverse diffusion steps and computes a measurement gradient through the diffusion prior at each step, resulting in higher runtime and memory costs than feed-forward restoration methods. PointDPS further assumes that the forward operator is known and sufficiently represents the actual measurement process. Operator mismatch and unmodeled sensor effects may therefore degrade reconstruction quality. \rev{The required parameters differ by operator: \textit{Drop Global} needs only the drop ratio, \textit{Drop Local} needs the anchors and their removal budgets, and \textit{Drop Occlusion} needs the viewpoint and the drop ratio. PointDPS tolerates a misspecified drop ratio (Fig.~3 of the main paper), but anchors and viewpoints are harder to obtain in practice, for example for local dropouts caused by specular reflections. The terminal guidance scale $\zeta_{\max}$ is selected for each category and operator by a grid search on the validation split (\cref{tab:step_size_hyperparams}), which requires ground-truth shapes. The same $\zeta_{\max}$ remains effective under the misspecified drop ratio in Fig.~3 of the main paper, but choosing it for a new category or operator without ground truth remains open.} Finally, the pairwise Energy Distance introduces a quadratic computational component with respect to the point count, which may become significant for substantially higher-resolution point clouds. \rev{Sorting 1D random projections reduces this cost to $O(N\log N)$ per projection while preserving the Energy Distance in expectation up to a constant.} Future work could address these limitations through faster diffusion solvers, uncertain-operator estimation, and approximate or hierarchical set discrepancies.

\end{document}